%% file: main.tex
\documentclass[10pt,twocolumn,letterpaper]{article}

\usepackage[pagenumbers]{cvpr}    
\usepackage{times}
\usepackage{microtype}

\usepackage{amsmath}
\usepackage{amssymb}
\usepackage{amsfonts}
\usepackage{mathtools}
\usepackage{bm}

\usepackage{graphicx}
\usepackage{adjustbox}
\usepackage{rotating}

\usepackage{booktabs}
\usepackage{multirow}
\usepackage{array}
\usepackage{tabularx}
\usepackage{makecell}
\usepackage{threeparttable}
\usepackage{siunitx}

\usepackage[table]{xcolor}
\usepackage{enumitem}

\newcommand{\meng}[1]{\textcolor{red}{#1}}
\newcommand{\hy}[1]{\textcolor{blue}{#1}}

\input{preamble}

\definecolor{cvprblue}{rgb}{0.21,0.49,0.74}
\usepackage[pagebackref,breaklinks,colorlinks,allcolors=cvprblue]{hyperref}

\def\confName{CVPR}
\def\confYear{2027}

\title{Privacy-Preserving Token Adaptation for Geometric Foundation Models}

\author{Yunpeng Zhou$^{1}$ \qquad Hsin-Ying Lee$^{2}$ \qquad Meng Tang$^{2}$\\
$^{1}$Nanjing University of Information Science and Technology\\
$^{2}$University of California, Merced}

\renewcommand{\hy}[1]{#1}
\renewcommand{\meng}[1]{#1}

\begin{document}
\maketitle
\input{sections/0_abstract}
\input{sections/1_intro}
\input{sections/2_related_work}
\input{sections/3_problem_setup}
\input{sections/4_method}
\input{sections/5_experiments}
\input{sections/6_discussionandconclusion}

\clearpage

\input{sections/llm_statement}
{
    \small
    \bibliographystyle{ieeenat_fullname}
    \bibliography{main}
}

\input{sections/X_suppl}

\end{document}

%% file: preamble.tex
\usepackage{fix-cm}

\renewcommand{\paragraph}[1]{\vspace{0em}\noindent\textbf{#1}}



%% file: sections/0_abstract.tex
\begin{abstract}
Geometric foundation models are emerging models that infer 3D geometry from images and have many applications.
For example, augmented and virtual reality systems rely on camera pose and scene reconstruction to place virtual content.
In cloud-based visual localization, devices such as AI glass send encoder tokens to a server for cross-view aggregation and inference.
To our knowledge, we give the first systematic study that source-image appearance can be reconstructed via e.g., CNN-based and diffusion-based attacks from per-image tokens and cross-view tokens for multiple foundation models.
We propose simple yet effective token adaptation consisting of latent-space token quantization and alignment to decouple geometry from appearance for each image independently before cross-view attention.
In stage 1, we learn latent-space token quantization using geometric supervision and an adversarial objective that deteriorates image reconstruction in inversion attack.
In stage 2, we fix latent-space quantization and train an alignment module using only geometric supervision.
Our evaluation spans three models and four datasets with primary focus on privacy-preserving visual localization and natural extension to depth estimation, point maps, dense correspondence, and multiview geometry.
For Pi3 on DL3DV, our method retains \textbf{96.6\%} of the pose AUC@20 obtained with the original model, while reconstruction PSNR drops from \textbf{21.28} to \textbf{15.04\,dB} under inversion attacks.
Our general framework also achieves better utility-privacy trade-off for other geometric tasks compared to baseline methods on privacy-preserving.
\end{abstract}

%% file: sections/1_intro.tex
\section{Introduction}
\label{sec:intro}

\begin{figure}[t]
    \centering
    \includegraphics[width=\columnwidth]{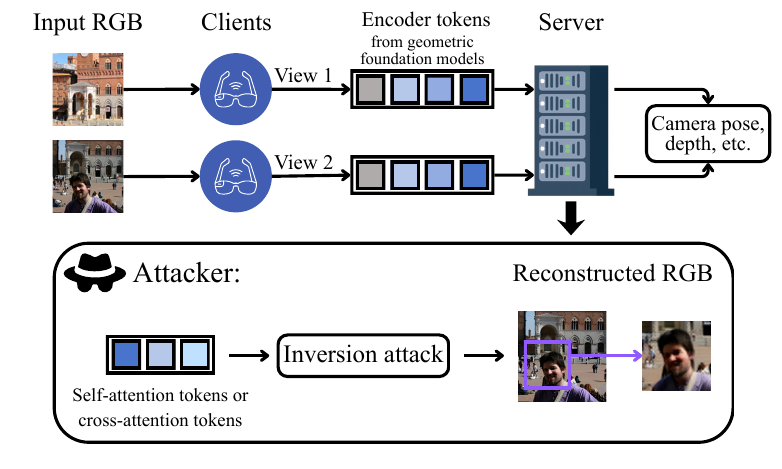}
    \caption{\textbf{Client--server setting and reconstruction threat.}The client encodes each view independently, and the server uses both sets of shared tokens to infer geometry. The attacker reconstructs each image from its corresponding tokens, one view at a time.}
    \label{fig:client_server}
\end{figure}

\begin{figure*}[t]
    \centering
    \includegraphics[width=\textwidth]{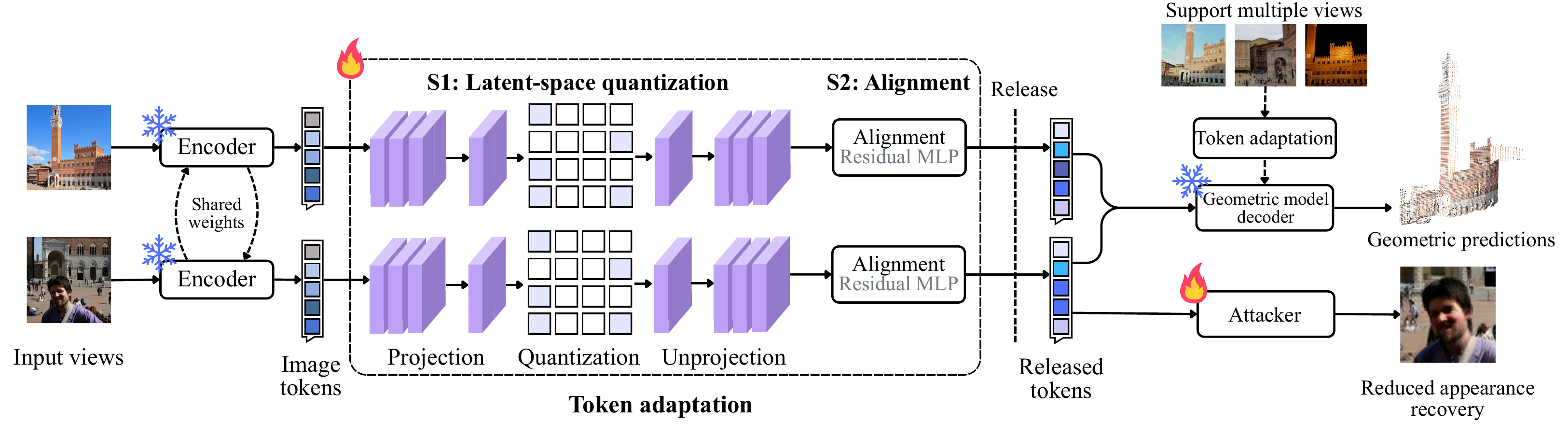}
    \caption{\textbf{Limiting appearance reconstruction while
    retaining geometry.}
    Our method adapts single-image tokens for frozen geometric
    models and limits appearance recovery under independently
    adapted reconstruction attacks.}
    \label{fig:teaser}
\end{figure*}

Geometric foundation models~\cite{DBLP:conf/cvpr/WangCKV0N25,DBLP:conf/cvpr/Wang0CCR24,DBLP:conf/eccv/LeroyCR24,DBLP:journals/corr/abs-2507-13347} estimate camera pose~\cite{DBLP:conf/cvpr/DongWLCFK025}, predict depth, and reconstruct 3D scenes from images with a feed-forward transformer, supporting applications in augmented and virtual reality, robotics, and autonomous driving.
For example, augmented and virtual reality systems require accurate camera pose and scene reconstruction to place virtual content.
\meng{Prior work shows the volunerability of deep features and sparse scene
representaitons~\cite{DBLP:conf/cvpr/MahendranV15,DBLP:conf/cvpr/PittalugaKKS19} for inversion attack, motivating us to investigate how much visual content can be recovered from the dense image tokens from recent geometric foundation models.}
\meng{These models such as VGGT~\cite{DBLP:conf/cvpr/WangCKV0N25} and Reloc3R~\cite{DBLP:conf/cvpr/DongWLCFK025} are all based on transformer with self-attention for image encoder and cross-attention for cross-view decoder.}
\meng{Fig.~\ref{fig:client_server} shows our problem setting with cloud-based visual localization in which the clident, e.g., AR glass from each user, sends encoder tokens to a server for cross-view aggregation.}
%

\meng{We consider a server-side attacker that knows the tokens from clients and can train a reconstruction model on auxiliary image–token pairs.}
\meng{At test time, the attacker seeks to reconstruct a previously unseen image from its encoder tokens.}
\meng{We evaluate diffusion-based reconstruction~\cite{DBLP:conf/iclr/ZhengMTX26} and other inversion models and examine whether access to tokens from neighboring views improves reconstruction.}
\meng{Across three models, we find that the original tokens reveal recognizable scene appearance and, in some cases, preserve enough detail to recover legible text and faces.}
\meng{To the best of our knowledge, this is the first systematic study of reconstruction leakage from image tokens for geometric foundation models.}

\meng{
To mitigate reconstruction leakage, we learn a plug-in module that adapts per-image tokens while keeping the geometric foundation model frozen.
The client adapts each image's tokens before its matching views are known, so the module must suppress appearance cues while retaining the texture and local structure needed to establish correspondences across views.
In other words, the adapter must disentangle geometric features from appearance.
%
Previous work on privacy-preserving representation learning also adapts features for different models.
NinjaDesc~\cite{DBLP:conf/cvpr/NgKLDYSIBMS22} and TrustCLIP~\cite{DBLP:conf/eccv/AthanasiouPYMSRHSST26} likewise seek to limit reconstruction while preserving utility for local descriptor matching and vision-language tasks, respectively.
While NinjaDesc and TrustCLIP adapt representations for local feature matching and CLIP, respectively, our method adapts dense visual tokens for cross-view inference in frozen geometric foundation models.
}


\meng{Specifically, we train the token adaptation module in two stages.}
\meng{In the first stage, we learn latent-space token quantization that projects tokens to latent space and maps continuous latents to discrete codes~\cite{DBLP:conf/iclr/MentzerMAT24}.}
Prior work uses descriptor quantization to reduce storage costs in visual localization~\cite{DBLP:conf/eccv/LaskarMBWK24}, \meng{while we use quantization to limit the information available for image reconstruction.}
\meng{Geometric supervision encourages the transform to retain cues needed for cross-view inference, while an adversarial reconstruction objective discourages it from retaining recoverable scene appearance~\cite{DBLP:conf/aaai/XiaoTSC020}.}
\meng{However, the quantization can discard useful geometric cues and make the remaining cues harder for the frozen model to use.}
This motivates our second stage that fixes the latent-space token quantization and trains an alignment module using only geometric supervision.
\meng{Because the alignment module changes the tokens sent to the server, we independently train reconstruction attackers on the final shared tokens to evaluate leakage.}

%
\meng{While we address privacy-preserving visual localization with geometric foundation model, our framework also applies to other geometric tasks such as depth estimation, point map prediction, and dense correspondence.}
We evaluate Reloc3r, Pi3, and VGGT on multiple datasets including
DL3DV~\cite{DBLP:conf/cvpr/LingSTZXWYGYLLS24},
MegaDepth~\cite{DBLP:conf/cvpr/LiS18},
SUN3D~\cite{DBLP:conf/iccv/XiaoOT13}, and ScanNet1500.
For Pi3 on DL3DV, the adapted tokens retain \textbf{96.6\%} of pose
AUC@20 obtained with the original tokens, while reconstruction
PSNR drops from \textbf{21.28} to \textbf{15.04\,dB} under the evaluated attacks.
Our token adaptation method also supports geometric inference with multiple input views.

Our contributions are summarize as follows:

\begin{itemize}
    \item We identify and characterize reconstruction leakage in geometric foundation models, showing that inversion attackers can recover recognizable scene appearance from shared per-image tokens.
    \item We introduce a plug-in module for frozen geometric foundation models. For training, we first learn a quantized token transform that limits reconstruction, then fix the transform and train an adapter to recover geometric utility.
    \item We demonstrate a better privacy--utility trade-off than competing baselines for visual localization, achieving lower reconstruction quality at comparable pose accuracy. \item Our general framework also better preserves privacy of other tasks such as depth estimation, point map prediction, and dense correspondence.

\end{itemize}

%% file: sections/2_related_work.tex
\section{Related Work}

\noindent\textbf{Geometric Foundation Models.}
\meng{Geometric foundation models infer camera pose and scene geometry from a pair or multiple images.}
DUSt3R~\cite{DBLP:conf/cvpr/Wang0CCR24} predicts paired point maps, MASt3R~\cite{DBLP:conf/eccv/LeroyCR24} extends it to dense
matching, and Reloc3r directly estimates relative camera
pose~\cite{DBLP:conf/cvpr/DongWLCFK025}.
More recent multi-view models including VGGT~\cite{DBLP:conf/cvpr/WangCKV0N25} and $\pi^3$~\cite{DBLP:journals/corr/abs-2507-13347} support pose, depth, and point map prediction.
PaceVGGT~\cite{DBLP:journals/corr/abs-2605-08371} and FastVGGT~\cite{DBLP:conf/iclr/ShenZQZJZC26} accelerate inference by pruning and merging
tokens, respectively, and QVGGT~\cite{DBLP:conf/cvpr/PanWW26} quantizes the model for efficient
inference.
\meng{These models are all based on transformer and follow encoder-decoder architecture, with self-attention for image encoder followed by cross-attention between images for decoder.}
We keep the pretrained model fixed and adapt visual tokens from image encoder, examining both geometric utility and appearance recoverability.

\noindent\textbf{Privacy-Preserving Visual Localization.}
\meng{It is known that sparse structure-from-motion models can reveal recognizable scene appearance~\cite{DBLP:conf/cvpr/PittalugaKKS19}.}
\meng{Prior privacy-preserving localization methods} protect map points or query keypoints through
geometric lifting and coordinate
obfuscation~\cite{DBLP:conf/cvpr/SpecialeSKSP19,DBLP:conf/iccv/SpecialeSSP19,DBLP:conf/iccv/PanSLP23,DBLP:conf/cvpr/KimMH26},
or protect descriptors through affine subspaces and local
differential privacy~\cite{DBLP:conf/cvpr/DusmanuSSP21,DBLP:conf/iccv/PittalugaZ23}.
Other methods change the sensing modality or suppress keypoints
on people~\cite{DBLP:journals/tip/KimKZWKMW25,DBLP:journals/corr/abs-2608-23012},
or use semantic labels, feature fields, and obfuscated
images~\cite{DBLP:conf/cvpr/PietrantoniHSC23,DBLP:conf/cvpr/PietrantoniCS25,DBLP:journals/corr/abs-2508-18971,DBLP:journals/corr/abs-2604-12068}.
%
At the representation level, product quantization compresses
localization descriptors~\cite{DBLP:conf/eccv/LaskarMBWK24}.
%
Related approaches use channel pruning, video anonymization,
or adversarial
learning~\cite{DBLP:conf/cvpr/0005CGZV0R21,DBLP:conf/iccv/XiaLLHTZ25,DBLP:conf/iclr/FioresiDS26,DBLP:conf/eccv/WuWWJ18,DBLP:conf/aaai/XiaoTSC020}.
NinjaDesc~\cite{DBLP:conf/cvpr/NgKLDYSIBMS22} and TrustCLIP~\cite{DBLP:conf/eccv/AthanasiouPYMSRHSST26} use adversarial training for local matching
and vision--language tasks,
respectively.
In our setting, the client computes dense tokens independently for
each image before its matching views are known, followed by cross-attention layers between views.
We adapt the dense per-image tokens shared by freezing geometric foundation models and use supervision from cross-view predictions to reduce appearance leakage while retaining pose accuracy.
%

\noindent\textbf{Feature and Token Inversion.}
\meng{Inversion attack} recovers appearance from visual features and helps probe what frozen encoders
retain~\cite{DBLP:conf/cvpr/MahendranV15,DBLP:conf/cvpr/DosovitskiyB16,DBLP:conf/wacv/AllakhverdovTGK26}.
In localization, sparse scene models can reveal appearance, while
descriptor neighborhoods can expose obfuscated point
locations~\cite{DBLP:conf/cvpr/PittalugaKKS19,DBLP:conf/3dim/ChelaniBKSK25}.
Conditional diffusion can reconstruct images from protected
localization representations~\cite{DBLP:conf/eccv/PietrantoniSC26}.
Attacks on distributed inference have targeted obfuscated activations
or operated with limited model
access~\cite{DBLP:conf/nips/YangLWHRXY22,DBLP:journals/corr/abs-2511-15316}.
Returned camera poses and scene coordinate model weights are distinct
sources of leakage~\cite{DBLP:conf/cvpr/ChelaniSKK23,DBLP:conf/eccv/NasypanyiCOKR26}.
Outside the attack setting, image tokenizers and generative decoders
recover appearance from compact codes or visual
features~\cite{DBLP:conf/cvpr/WangZFDS25,DBLP:conf/icml/0001AMFKAEZD25,DBLP:conf/iclr/ChenCCXYTL025,DBLP:conf/iclr/ZhengMTX26,DBLP:journals/corr/abs-2204-06125}.
GARD decodes RGB from refined geometric features for image
restoration~\cite{DBLP:journals/corr/abs-2605-26230}.
Reconstruction scores do not necessarily reflect what people can
recognize in the resulting images~\cite{DBLP:conf/nips/SunGSLL023}.
%
\meng{We extend token inversion analysis to per-image tokens shared by geometric foundation models and introduce a two-stage defense that reduces appearance reconstruction while preserving utility.}

%% file: sections/3_problem_setup.tex
\section{Analysis of Privacy Leakage in Geometric Foundation Models}
\label{sec:problem_setup}

\begin{figure}[t]
    \centering
    \includegraphics[width=0.9\columnwidth]{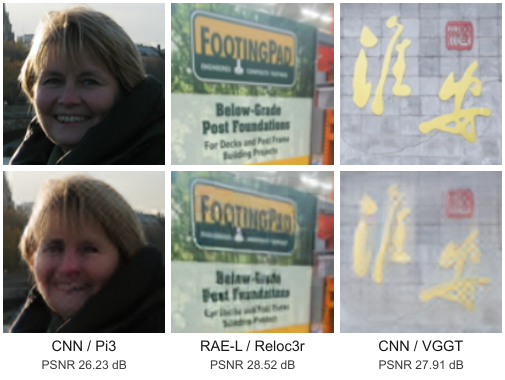}
    \caption{\textbf{Inversion attack on visual tokens from geometric foundation models reveals private information such as text and faces.}
    We show CNN- and RAE-L-based reconstructions from original
tokens of the indicated backbones.
    Each attacker is independently trained for 192 epochs.
    Reported metrics are computed over the full image.}
    \label{fig:token_leakage}
\end{figure}

We are interested in whether visual tokens from geometric foundation models reveal detailed scene appearance.
Geometric prediction and appearance recovery place different
demands on image representation.
Tokens used to estimate cameras and scene structure can also
expose visual content from the source image.
%
We consider cloud-based visual localization with transformer-based model such as Reloc3R~\cite{DBLP:conf/cvpr/DongWLCFK025}, which consists of per-image encoder with self-attention layers and cross-image decoder with cross-attention layers.

Fig.~\ref{fig:client_server} shows our attack model for which an attacker has access to visual tokens on a server.
For an image $I_i$, a frozen encoder $E$ produces per-image tokens
$X_i=E(I_i)$.
The inversion attacker fits paired $X_i$ tokens and source images during training.
At test time, its input simply consists of tokens $X_i$.
The target RGB image, geometric ground truth, and matching views are excluded from its inputs.
We explore various inversion attackers such as CNN,RAE-L and RAE-DiT~\cite{DBLP:conf/iclr/ZhengMTX26} attackers. See Sec.~\ref{sec:supp-rae-dit} of the supplementary material for architecture details.
With the encoder frozen, we optimize only the attacker parameters
$\psi$. Let $\hat{I}_i$ denote the attacker's reconstruction of the
source image $I_i$. We minimize the following objective over the
training examples:
\begin{equation}
\begin{aligned}
\min_{\psi}\;\mathbb{E}_{i}\big[
    &\operatorname{MAE}(\hat{I}_i,I_i)
    + \lambda_{LIPIS}\,\operatorname{LPIPS}(\hat{I}_i,I_i) \\
    &+ \lambda_{grad}\,\mathcal{L}_{\mathrm{grad}}(\hat{I}_i,I_i)
\big].
\end{aligned}
\end{equation}
Here MAE averages absolute differences over
pixels and RGB channels, while LPIPS~\cite{DBLP:conf/cvpr/ZhangIESW18}
measures perceptual differences in deep feature space.
For $\mathcal{L}_{\mathrm{grad}}$, we compute horizontal and vertical
differences between adjacent pixels in each image, then sum the MAEs
between the reconstruction and source differences in the two directions.
%
See Sec.~\ref{sec:supp-attack-budget} of the supplementary material
for a comparison across attacker training budgets.

Figure~\ref{fig:token_leakage} shows that reconstructions from
the original tokens can reveal readable text and recognizable
faces. Reconstruction quality varies across backbones and attackers
(Table~\ref{tab:dl3dv_full_recon}). Pietrantoni et al.~\cite{DBLP:conf/eccv/PietrantoniSC26} use
conditional diffusion to invert protected localization features.
Our separate RAE-DiT attack~\cite{DBLP:conf/iclr/ZhengMTX26} maps
original Reloc3r tokens to RAE latents using a learned bridge, then
refines them with a frozen DiT before RGB decoding.
These findings motivate adapting the tokens to limit appearance
recovery while retaining the cues needed for cross-view geometry.

\input{tables/table6_reconstruction_qua}



%% file: tables/table6_reconstruction_qua.tex
\begin{table}[t]
\centering
\caption{\textbf{Reconstruction from original encoder tokens on DL3DV.}
Entries give PSNR (dB) / W-SSIM / LPIPS on the test set.
$^{*}$ denotes a diffusion-based attack.}
\label{tab:dl3dv_full_recon}

\begingroup
\scriptsize
\setlength{\tabcolsep}{2pt}
\renewcommand{\arraystretch}{0.92}
\begin{tabular*}{\columnwidth}{@{\extracolsep{\fill}}lccc@{}}
\toprule
Backbone & CNN & RAE-L & RAE-DiT$^{*}$~\cite{DBLP:conf/iclr/ZhengMTX26} \\
\midrule
Reloc3r & 24.22/0.75/0.14 & 28.61/0.9183/0.0549 & 22.489/0.5839/0.0406 \\
Pi3     & 21.28/0.62/0.19 & 21.47/0.6321/0.1663 & 18.48/0.4134/0.0735 \\
VGGT    & 20.98/0.62/0.22 & 21.54/0.6358/0.1579 & 17.62/0.4547/0.0934 \\
\bottomrule
\end{tabular*}
\endgroup
\end{table}

%% file: sections/4_method.tex
\section{Method}
\label{sec:method}

\begin{figure}[t]
    \centering
    \includegraphics[width=\columnwidth]{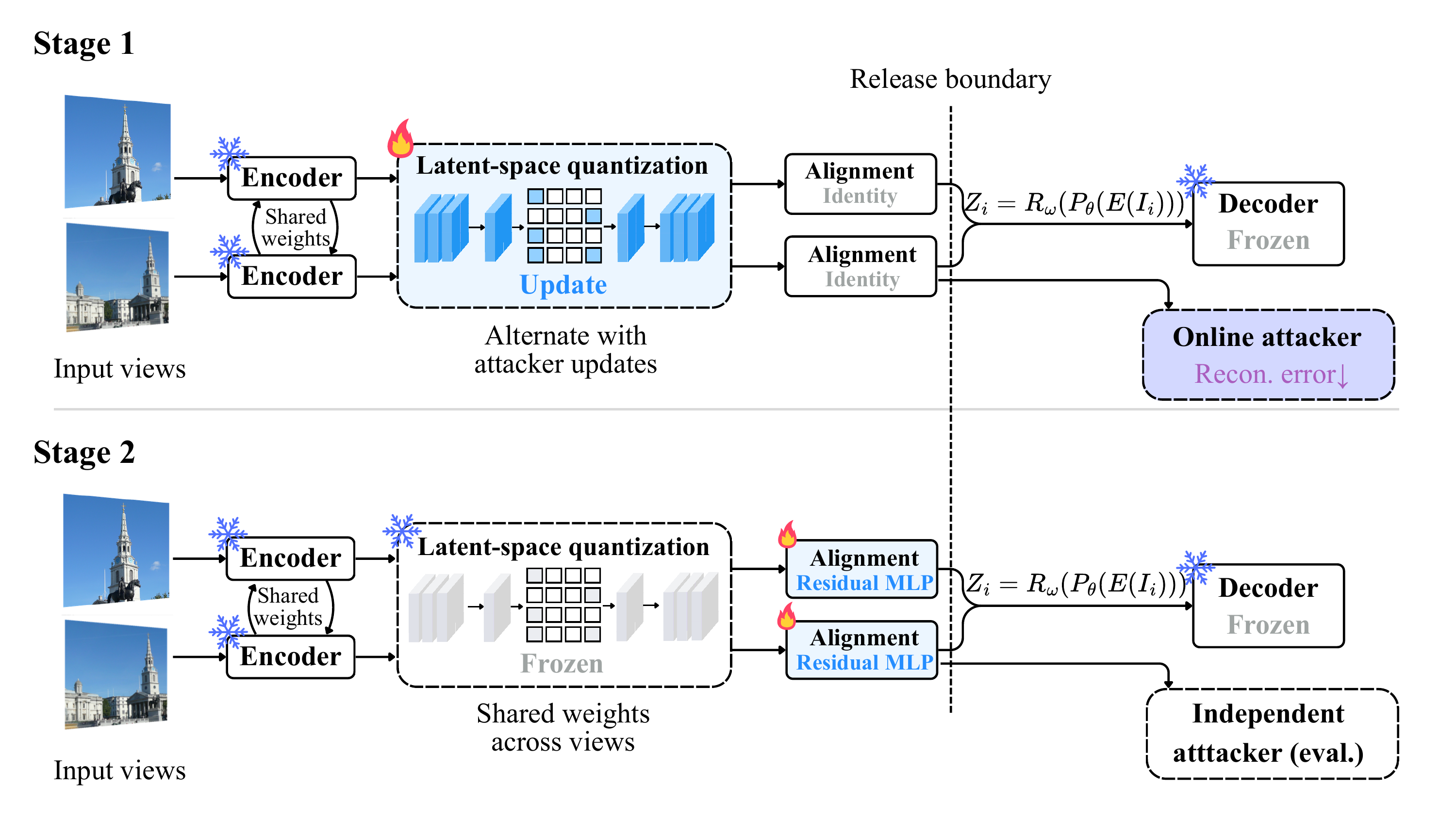}
    \caption{\textbf{Two-stage token adaptation.}
    Stage~1 alternates updates to the quantization module and the
    online attacker while the alignment module acts as identity.
    Stage~2 freezes the quantization module and trains only the
    alignment module using geometric supervision. Token adaptation applies to each view independently.}
    \label{fig:method}
\end{figure}

\meng{To mitigate the privacy issue identified in Sec.~\ref{sec:problem_setup}, we propose plug-in token adaption for per-image encoder tokens. We give an overview of our two staged adaptation in Sec.~\ref{sec:adaptation_overview} and detail each stage including latent-space token quantization in Sec.~\ref{sec:quantization} and alignment in Sec.~\ref{sec:alignment}.}
We apply our token adaptation method to Reloc3r, VGGT, and Pi3, keeping each geometric foundation model frozen throughout training.

%
%

\subsection{Single-Image Token Adaptation}
\label{sec:adaptation_overview}

A frozen encoder $E$ maps image $I_i$ to tokens
$X_i=E(I_i)\in\mathbb{R}^{N\times D}$, where $N$ is the number
of visual tokens and $D$ is the token dimension.
The latent-space quantization $P_\theta$ processes each token without
changing its spatial position:
\begin{equation}
q_i=Q_b(C_\theta(X_i)), \qquad
Z_i=R_\omega(D_\theta(q_i)).
\label{eq:publication_interface}
\end{equation}
Here $C_\theta$ reduces the token dimension, $Q_b$ quantizes each latent coordinate to $b$ bits, and $D_\theta$ restores the original
token dimension.
These three operations form $P_\theta$.
The alignment module $R_\omega$ maps the quantized tokens to
the final floating-point tokens $Z_i$, which are sent to the server for cross-view inference.

\subsection{Stage 1: Latent-Space Quantization}
\label{sec:quantization}

\noindent\textbf{Dimensionality reduction and quantization} We subtract a fixed training-set token mean and linearly
project each token from 1024 to 256 channels through $C_\theta$. An MLP
with residual and layer normalization follows to refine the projected token, which is
then divided by fixed channel scales. PCA fitted on training
tokens initializes the projection and unprojection layers~\cite{DBLP:books/sp/Jolliffe86}. The quantizer clips
each normalized coordinate to $[-1,1]$ and rounds it to one of
$2^b$ equally spaced levels (eight for the default $b=3$).
We use hard rounding during training and inference and a clipped
straight-through gradient during
training~\cite{DBLP:journals/corr/BengioLC13}.
$D_{\theta}$ restores the channel scales and unprojects tokens to dimension $D$.

\noindent\textbf{Adversarial Learning} With the alignment module fixed at its identity parameters
$\omega_0$, we train the quantization module and an online attacker:
\begin{equation}
\min_{\theta}\max_{\psi}\;
\mathcal L_{\mathrm{task}}(\theta,\omega_0)
-\lambda_{\mathrm{priv}}
 \mathcal D_{\mathrm{rec}}(\theta,\omega_0,\psi),
\label{eq:two_stage_training}
\end{equation}
\vspace{-2pt}
where $\psi$ denotes the online attacker parameters and
$\lambda_{\mathrm{priv}}$ weights the reconstruction term.
The geometric loss $\mathcal L_{\mathrm{task}}$ is computed from
the frozen model's predictions. For pose estimation, it penalizes
relative rotation error and disagreement between the predicted and ground-truth relative translation directions.
Depth supervision penalizes centered log-depth residuals on valid pixels. Joint supervision combines the pose and depth losses with fixed weights.
The reconstruction
error $\mathcal D_{\mathrm{rec}}$ is the mean
$1-\operatorname{WindowSSIM}$ between reconstructed and source
images. The geometric model uses both views of a training pair,
while the online attacker reconstructs one view from its own tokens.
NinjaDesc~\cite{DBLP:conf/cvpr/NgKLDYSIBMS22} also uses adversarial
reconstruction training, with local descriptor matching as its task.
\meng{Our token adaptation is different from MLP-based NinjaNet~\cite{DBLP:conf/cvpr/NgKLDYSIBMS22}, and we focus on end-to-end geometric foundation models with geometric loss rather than descriptor matching.}

For an attacker update, we detach the tokens and update only
$\psi$ to reduce reconstruction error. For a quantization update,
we hold the attacker weights fixed and backpropagate through its
input. Only $\theta$ is updated, reducing geometric loss while
increasing reconstruction error.


\subsection{Stage 2: Alignment}
\label{sec:alignment}

Even when the quantized tokens retain useful geometric cues,
the frozen cross-view layers may not use those cues effectively.
Stage~2 adjusts how the quantized tokens are presented to those
layers while keeping the quantized representation fixed.
The alignment module adds a learned residual to each expanded token.
The residual branch applies non-affine layer normalization,
a $1024\!\to\!128$ linear layer, GELU, and a
$128\!\to\!1024$ linear layer.

\noindent\textbf{Initialization of alignment module.}
We initialize the weights and bias of the final linear layer to
zero, so the residual branch initially outputs zero and the alignment
module acts as the identity. This applies the same initialization
principle as ControlNet's zero convolutions~\cite{DBLP:conf/iccv/ZhangRA23}.

We freeze the entire quantization module, including the unprojection
layer, at $\theta^\star$ and minimize
$\mathcal L_{\mathrm{task}}(\theta^\star,\omega)$ over the alignment
parameters $\omega$ alone. The skip connection carries the quantized
token, with no bypass from RGB or features before the latent quantization layer.
Stage~2 uses no reconstruction loss and does not update the online attacker.
At inference, each view independently produces its shared tokens $Z_i$ after alignment.
The frozen geometric model then
combines tokens across views.

\noindent\textbf{Independent reconstruction attacks.}
For leakage evaluation, we fix each token representation and
train separate CNN and RAE-L attackers without reusing weights
from the online attacker. The CNN reshapes projected tokens into
a spatial grid and upsamples the features to predict RGB. RAE-L
adds two-dimensional positional embeddings to projected tokens
and uses a transformer to predict RGB patches. Both attackers receive encoder tokens $X_i$ when attacking the
original model and final shared tokens $Z_i$ when attacking our method. The loss is given in
Sec.~\ref{sec:problem_setup}; the attack budgets and checkpoint
selection protocol are described in detail in the experiments.

%% file: sections/5_experiments.tex
\section{Experiments}

\subsection{Implementation Details}

We use the same quantization and alignment architecture for
Reloc3r, Pi3, and VGGT, and train a separate set of weights
for each backbone. The adapted tokens enter Reloc3r's pairwise
decoder, Pi3's multiview decoder, or VGGT's aggregator. See Sec.~\ref{sec:supp_adaptation_implementation} of the supplementary
material for the layer-by-layer architecture and initialization of
the quantization and alignment modules.

\subsection{Experimental Setup}


\noindent\textbf{Datasets.}
For training and in-domain evaluation, we use scene-disjoint splits
of 40K training, 4K development, and 4K test pairs from each of
DL3DV~\cite{DBLP:conf/cvpr/LingSTZXWYGYLLS24} and
MegaDepth~\cite{DBLP:conf/cvpr/LiS18}.
SUN3D~\cite{DBLP:conf/iccv/XiaoOT13} and
ScanNet1500~\cite{DBLP:conf/cvpr/DaiCSHFN17} are used only for
out-of-domain evaluation.
On MegaDepth, we evaluate pose on the 4K test pairs.
Depth, point maps, and dense correspondence are evaluated on a
separate set of 128 pairs from 18 scenes with reference depth maps
and camera parameters.
See \emph{Experimental Protocol} in the supplementary material
for preprocessing and split details.

\noindent\textbf{Baselines.}
\hy{%
The original model uses the pretrained backbone without token adaptation.
PCA fitted on training data and scalar quantization serve as simple
compression baselines.
NinjaDesc~\cite{DBLP:conf/cvpr/NgKLDYSIBMS22} and
TrustCLIP~\cite{DBLP:conf/eccv/AthanasiouPYMSRHSST26} represent
adversarial approaches to limiting reconstruction.
SimVQ~\cite{DBLP:conf/iccv/ZhuLXXX25} and
DiVeQ~\cite{DBLP:conf/iclr/ValiBS26} test alternative quantization schemes.
We adapt these four methods to process each image's encoder tokens
before the backbone's frozen cross-view layers.
See \emph{Baselines and Operating-Point Selection} in the supplementary
material for implementation and alignment training details.
}


\noindent\textbf{Reconstruction attacks.}
For leakage evaluation, we freeze each model and its token-processing
modules. We train CNN and RAE-L~\cite{DBLP:conf/iclr/ZhengMTX26}
attackers to reconstruct images from the per-image tokens received by
the server: original encoder tokens, processed baseline tokens, or
our final shared tokens. We update only the evaluation attackers,
without reusing weights from the online attacker used during token
adaptation. In the mixed-dataset protocol, we train each attacker for 192 epochs
on pooled training images from DL3DV and MegaDepth and test it
separately on each dataset. Both attackers use MAE, LPIPS, and gradient losses. RAE-L attackers on the original encoder tokens
are trained without initialization from a prior attack checkpoint.
When another RAE-L attacker is initialized from one trained on these
tokens, we indicate this alongside the corresponding results.
See \emph{Reconstruction Attack Protocol} in the supplementary
material for data splits, loss weights, and checkpoint selection.


\noindent\textbf{Metrics.} Our metrics cover geometry utility and privacy.
\begin{itemize}[leftmargin=*,nosep]
    \item \textbf{Geometry utility:}
    \begin{itemize}[leftmargin=*,nosep,label=$\circ$]
        \item \textbf{Relative pose.} Pose retention is AUC@20 divided
        by the original model's AUC@20 under the same backbone,
        dataset, and input protocol.
        \item \textbf{Depth.} We report AbsRel and
        $\delta_1$~\cite{DBLP:conf/nips/EigenPF14} after matching each
        prediction's median depth to the ground-truth
        median~\cite{DBLP:conf/iccv/GodardAFB19}.
        \item \textbf{Point maps.} We report normalized root-mean-square
        error (nRMSE) after fitting a Sim(3) alignment to valid
        ground-truth points for each pair and method.
        \item \textbf{Dense correspondence.} PCK@2\% is the percentage
        of keypoints with error within 2\% of the target image diagonal.
    \end{itemize}
    \item \textbf{Privacy:} We report PSNR, windowed SSIM
    (W-SSIM)~\cite{DBLP:journals/tip/WangBSS04}, and
    LPIPS~\cite{DBLP:conf/cvpr/ZhangIESW18} on test images.
    Lower PSNR and W-SSIM and higher LPIPS indicate poorer
    reconstruction under the evaluated attack. We use development-set
    W-SSIM to select the attacker checkpoint and, where applicable,
    its initialization. All three test metrics come from the same
    selected checkpoint.
\end{itemize}

\input{tables/table1_main_results}

\subsection{Privacy-Preserving Camera Pose Estimation}
\label{sec:pose_privacy_results}

\begin{figure}[t]
    \centering
    \includegraphics[width=\columnwidth]{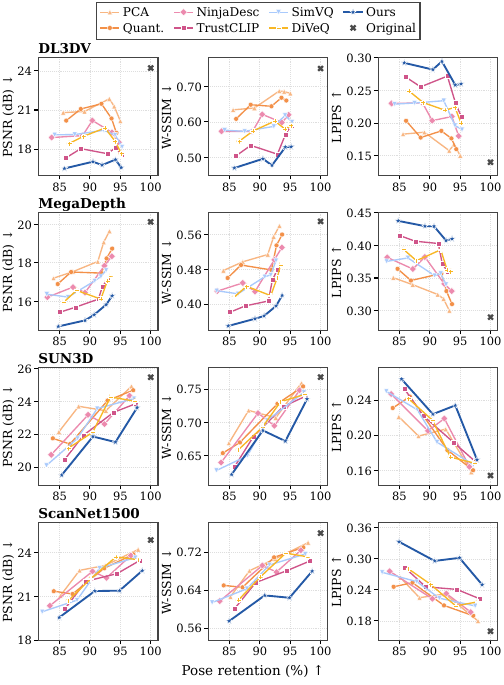}
    \caption{\hy{\textbf{Utility--privacy trade-offs on Reloc3r.}
    Each point is one configuration of a method.
    Over most of the pose-retention range, our method yields the poorest reconstruction on all four datasets,
    giving the best balance between utility and privacy.}}
    \label{fig:reloc3r_tradeoffs}
\end{figure}

%

\begin{figure}[t]
    \centering
    \includegraphics[width=\columnwidth]{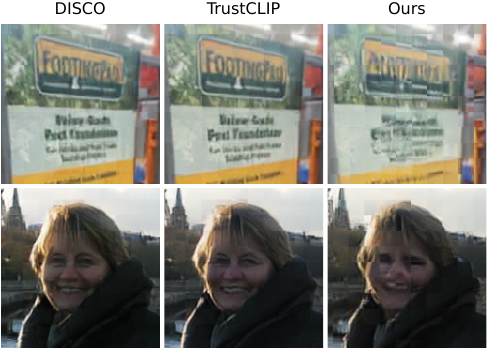}
    \caption{\textbf{Qualitative reconstructions.}
A DL3DV product sign (top) and a MegaDepth face (bottom)
reconstructed from Reloc3r tokens by independently trained
192-epoch RAE-L attackers. Each row uses the same crop across methods.}
    \label{fig:reconstruction_comparison}
\end{figure}

\hy{
Table~\ref{tab:pose_reconstruction_optimistic_target} compares pose
retention and reconstruction quality across three backbones and four datasets.
We train the token adaptation modules on DL3DV and MegaDepth and
use SUN3D and ScanNet1500 to assess out-of-domain generalization.
On ScanNet1500, pose retention ranges from 92.50\% for Pi3 to
98.62\% for Reloc3r.
In every setting, our method yields the lowest PSNR and W-SSIM and the highest LPIPS, while its pose retention are mostly higher.
%
%
Fig.~\ref{fig:reloc3r_tradeoffs} plots pose retention against reconstruction quality for each method on Reloc3r across all four datasets. Each point corresponds to an evaluated configuration, with pose
retention and reconstruction quality measured on the same token release.
Across this range, our method strikes the best balance between utility and privacy.
Fig.~\ref{fig:reconstruction_comparison} shows that our reconstructions retain less local detail than the baselines.
}

\subsection{\hy{Generalization beyond Two-View Pose}}
\label{sec:geometry_results}

\begin{figure*}[t]
    \centering
    \begin{minipage}[t]{\textwidth}
        \centering
        \includegraphics[width=\linewidth]{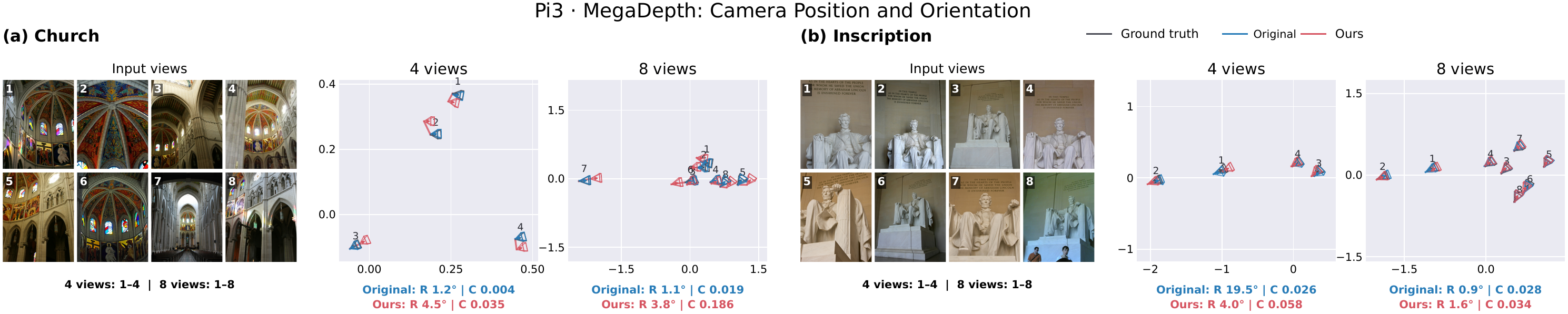}
        \caption{\hy{\textbf{Predicted camera poses versus ground truth on Pi3/MegaDepth.}
With four and eight views, cameras predicted from our tokens stay close
to ground truth, as do those from the original model.
R and C denote rotation and camera-center errors relative to ground truth.}}
        \label{fig:pose_qualitative}
    \end{minipage}

    \vspace{6pt}

    \begin{minipage}[b]{0.55\textwidth}
        \centering
        \includegraphics[width=\linewidth,trim={0 8bp 0 0},clip]
        {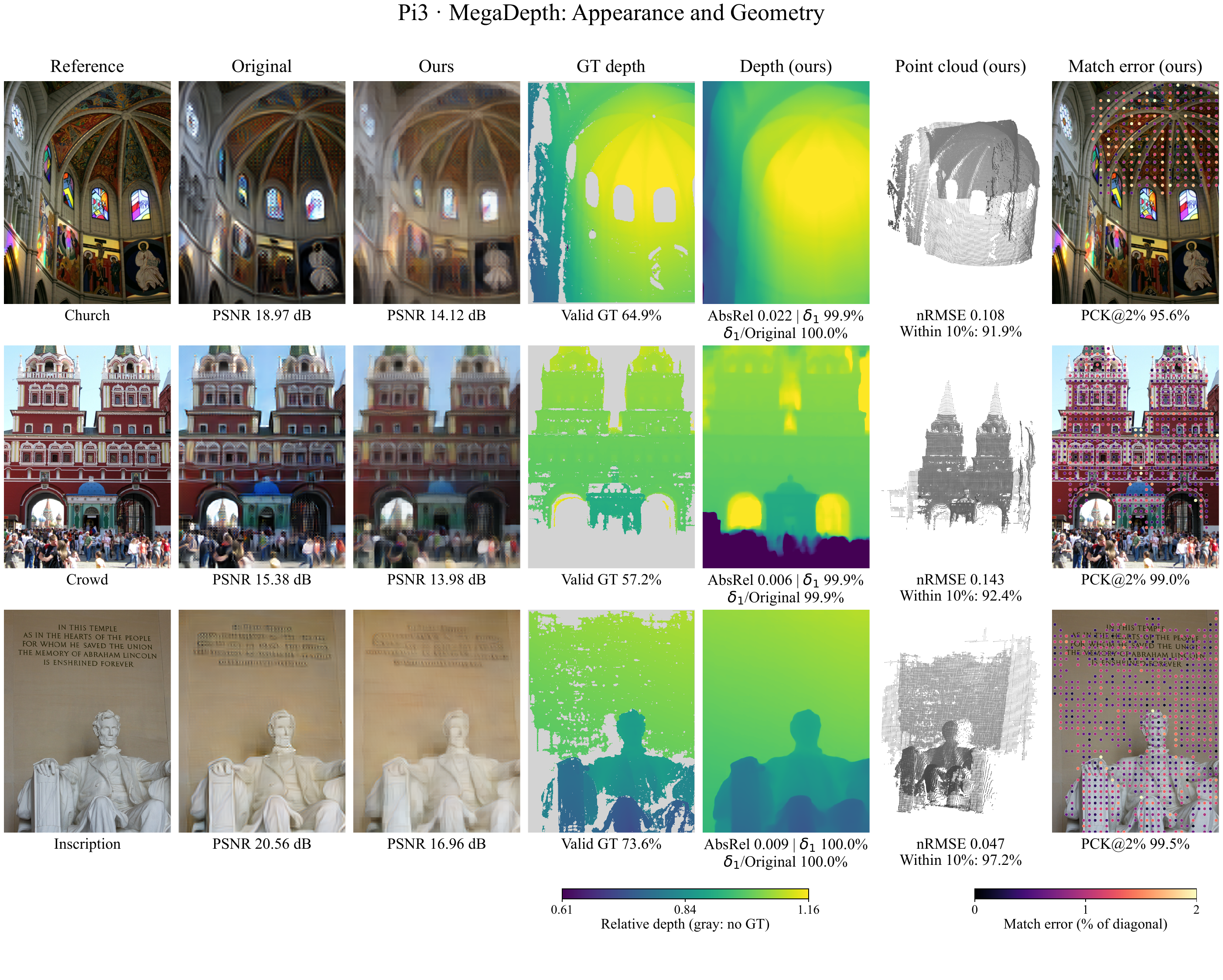}
        \caption{\hy{\textbf{Appearance and geometry on Pi3/MegaDepth.}
        Reconstructions from our tokens lose fine details such as text and faces,
        while depth, point maps, and correspondences predicted from the same tokens remain accurate.}}
        \label{fig:multigeometry_qualitative}
    \end{minipage}%
    \hfill
    \begin{minipage}[b]{0.41\textwidth}
        \centering
        \includegraphics[width=\linewidth]{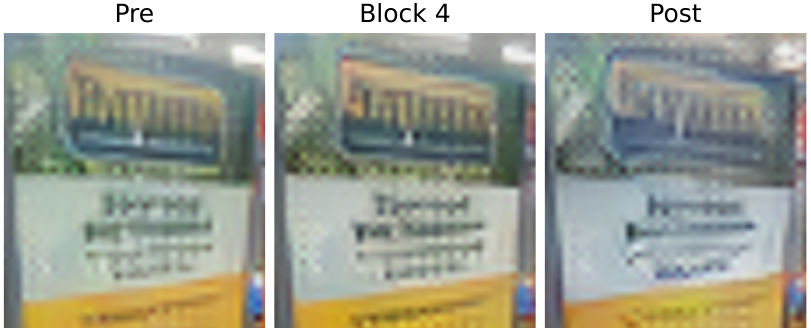}
        \par\vspace{2pt}
        \includegraphics[width=\linewidth]{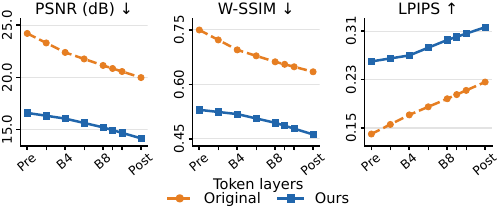}
        \caption{\hy{\textbf{Reconstruction across decoder layers on Reloc3r.}
        Top: Reconstructions from our tokens before interaction (Pre), block 4, and the final block (Post).
        Bottom: Reconstruction quality of a CNN attacker trained at each layer.
        Leakage is the most severe before interaction, where our method gives the largest reduction.}}
        \label{fig:layerwise_reconstruction}
    \end{minipage}
\end{figure*}

\noindent\textbf{Geometry beyond the supervised tasks.}
\hy{
Table~\ref{tab:geometry_pose} evaluates whether our shared tokens support geometric tasks that are not supervised during training.
With pose supervision alone, depth, point-map, and correspondence accuracy remain below that of the original model.
Adding depth supervision (Pose+Depth) narrows this gap, and the improvement extends to point maps and correspondence, which are never supervised.
For both Pi3 and VGGT on DL3DV and MegaDepth, Pose+Depth lowers point-map nRMSE and raises correspondance PCK@2\% over pose-only training, while pose retention stays similar.
Supervising a few geometric tasks is therefore enough to preserve the information that other geometric tasks rely on.
Fig.~\ref{fig:multigeometry_qualitative} shows depth, point maps, and correspondences alongside appearance reconstructions for selected Pi3 examples.
}

\input{tables/table2_multi-geo}


\noindent\textbf{Multi-view geometry.}
\hy{
The experiments above use image pairs, the only input Reloc3r supports.
Pi3 and VGGT, however, jointly process more views, and because our method adapts each image's tokens independently, it also applies to this setting.
Table~\ref{tab:multiview_geometry} therefore evaluates Pi3 and VGGT with four and eight input views.
Our method retains most of the original model's pose accuracy,
and its pose, depth, and correspondence accuracy change by at most 0.24 percentage points when the number of views doubles.
Fig.~\ref{fig:pose_qualitative} compares camera poses predicted by the original model and our method with the ground truth on Pi3 with four and eight input views.
}

\input{tables/table3_multiview}

\subsection{Ablation and Analysis}
\label{sec:ablation_analysis}

\noindent\textbf{Reconstruction across interaction layers.}
\hy{
We examine how reconstruction vulnerability varies across backbone layers, motivating token adaptation before cross-view interaction.
On Reloc3r/DL3DV, we read out target-view tokens before interaction, after decoder blocks 2, 4, 6, 8, 9, and 10, and after the final block,
and train a separate CNN attacker for 192 epochs at each readout.
As shown in Fig.~\ref{fig:layerwise_reconstruction}, reconstruction is easiest before interaction and becomes harder at later readouts.
For the original model, PSNR drops from 24.22\,dB before interaction to 19.98\,dB after the final block.
The pre-interaction tokens, which are exactly what each client sends to the server, are therefore the most vulnerable under the evaluated attacks.
Our method lowers reconstruction PSNR from these tokens to 16.59\,dB and maintains lower PSNR and higher LPIPS than the original model at later readouts, including the final block.
Adapting tokens before the decoder thus reduces leakage at the shared interface where reconstruction is most effective.
}

\input{tables/table4_ablation}

\input{tables/table5_attacker}

\noindent\textbf{Privacy training and alignment.}
On Pi3/DL3DV, adding the privacy objective with the bottleneck
architecture unchanged lowers CNN reconstruction PSNR from
20.21 to 15.92\,dB and reduces pose retention by 6.60 percentage
points. With the quantization module frozen, training only the alignment
module recovers 5.46 points. Independently retrained CNN attackers show
no rebound in reconstruction quality on the three reported
metrics. At the reported operating points, two-stage training
retains 96.58\% of the original model's pose AUC, compared with
95.32\% for joint optimization of the quantization and alignment modules, and
yields lower PSNR and W-SSIM and higher LPIPS.

\noindent\textbf{Comparison at similar pose utility.}
Table~\ref{tab:repair_ablation}(b) compares our \hy{method} with PCA,
scalar quantization, and TrustCLIP at pose retention between
95.88\% and 96.58\%. Our \hy{method} yields lower PSNR and W-SSIM
and higher LPIPS than these baselines at the reported operating
points.

\noindent\textbf{Sensitivity to the attacker.}
Table~\ref{tab:adaptive_attack_analysis} compares independently
adapted CNN and RAE-L attackers on \hy{tokens} from the original model,
the pose-only variant, the baselines, and our privacy-trained model.
We report results for each attacker separately to assess whether
the reduction in appearance recovery holds across architectures.
The four-view evaluation tests whether access to
\hy{the tokens of neighboring views} improves reconstruction over
\hy{a single view's tokens}, with target images and \hy{model}
checkpoints held fixed. Sec.~\ref{sec:supp-attacks} of the supplementary
material reports a comparison of external reconstruction
attackers on the original Reloc3r encoder tokens.
It also examines how reconstruction quality changes with the
attacker training budget. Future work could extend this protocol to
additional attacker architectures and training budgets to test how
far the observed reductions generalize.

%% file: tables/table1_main_results.tex
\begin{table*}[t]
\centering
\caption{\textbf{Pose retention and reconstruction leakage.}
Across backbones and datasets, our method yields the poorest reconstruction
at comparable or higher pose accuracy.
Pose is AUC@20 (\% of the original model's).
Lower PSNR and W-SSIM and higher LPIPS indicate poorer reconstruction.
$^{\dagger}$ SUN3D and ScanNet1500 are out-of-domain test sets
unseen during token adaptation training.}
\label{tab:pose_reconstruction_optimistic_target}

\begingroup
\fontsize{6.5}{7.5}\selectfont
\setlength{\tabcolsep}{1.6pt}
\renewcommand{\arraystretch}{1.10}
\setlength{\aboverulesep}{0pt}
\setlength{\belowrulesep}{0pt}
\sisetup{
  round-mode=places,
  round-pad=true,
  detect-weight=true,
  mode=text
}

\begin{tabularx}{\textwidth}{
@{}c>{\raggedright\arraybackslash}X
*{4}{
  S[table-format=3.2,round-precision=2]
  S[table-format=2.2,round-precision=2]
  S[table-format=1.2,round-precision=2]
  S[table-format=1.2,round-precision=2]
}@{}
}
\toprule
\multirow[c]{2}{*}{Backbone}
& \multirow[c]{2}{*}{Method}
& \multicolumn{4}{c}{\textbf{DL3DV}}
& \multicolumn{4}{c}{\textbf{MegaDepth}}
& \multicolumn{4}{c}{\textbf{SUN3D$^{\dagger}$}}
& \multicolumn{4}{c}{\textbf{ScanNet1500$^{\dagger}$}} \\
\cmidrule(lr){3-6}\cmidrule(lr){7-10}
\cmidrule(lr){11-14}\cmidrule(lr){15-18}
& &
{Pose$\uparrow$} & {PSNR$\downarrow$} & {W-SSIM$\downarrow$} & {LPIPS$\uparrow$}
& {Pose$\uparrow$} & {PSNR$\downarrow$} & {W-SSIM$\downarrow$} & {LPIPS$\uparrow$}
& {Pose$\uparrow$} & {PSNR$\downarrow$} & {W-SSIM$\downarrow$} & {LPIPS$\uparrow$}
& {Pose$\uparrow$} & {PSNR$\downarrow$} & {W-SSIM$\downarrow$} & {LPIPS$\uparrow$} \\
\midrule

\multirow[c]{8}{*}{\rotatebox[origin=c]{90}{\textbf{Reloc3r}}}
& Original
& 100.00 & 24.22 & 0.75 & 0.14
& 100.00 & 20.13 & 0.59 & 0.29
& 100.00 & 25.47 & 0.768 & 0.154
& 100.00 & 24.86 & 0.76 & 0.16 \\
& PCA
& 95.01 & 20.15 & 0.68 & 0.15
& 93.22 & 19.65 & 0.58 & 0.30
& 96.84 & 24.92 & 0.759 & 0.158
& 97.94 & 24.21 & 0.74 & 0.18 \\
& Quantization
& 94.36 & 19.25 & 0.66 & 0.16
& 93.66 & 18.74 & 0.56 & 0.31
& 97.12 & 24.68 & 0.754 & 0.160
& 97.16 & 23.88 & 0.73 & 0.19 \\
& NinjaDesc~\cite{DBLP:conf/cvpr/NgKLDYSIBMS22}
& 94.75 & 18.53 & 0.62 & 0.18
& 93.62 & 18.34 & 0.53 & 0.33
& 96.53 & 24.35 & 0.748 & 0.164
& 96.75 & 23.80 & 0.724 & 0.197 \\
& TrustCLIP~\cite{DBLP:conf/eccv/AthanasiouPYMSRHSST26}
& 95.17 & 17.60 & 0.59 & 0.21
& 92.90 & 17.13 & 0.48 & 0.36
& 97.48 & 23.85 & 0.739 & 0.170
& 98.18 & 23.45 & 0.701 & 0.223 \\
& SimVQ~\cite{DBLP:conf/iccv/ZhuLXXX25}
& 95.30 & 18.18 & 0.60 & 0.19
& 92.66 & 17.61 & 0.50 & 0.34
& 97.26 & 24.17 & 0.745 & 0.166
& 97.47 & 23.65 & 0.716 & 0.209 \\
& DiVeQ~\cite{DBLP:conf/iclr/ValiBS26}
& 95.15 & 17.67 & 0.59 & 0.20
& 93.41 & 17.32 & 0.49 & 0.36
& 97.39 & 24.01 & 0.742 & 0.168
& 97.90 & 23.51 & 0.710 & 0.217 \\
\rowcolor{black!8}
\cellcolor{white}
& \textbf{Ours}
& \bfseries 95.15 & \bfseries 16.59 & \bfseries 0.53 & \bfseries 0.26
& \bfseries 93.67 & \bfseries 16.29 & \bfseries 0.42 & \bfseries 0.41
& \bfseries 97.77 & \bfseries 23.62 & \bfseries 0.735 & \bfseries 0.172
& \bfseries 98.62 & \bfseries 22.76 & \bfseries 0.68 & \bfseries 0.25 \\
\midrule

\multirow[c]{8}{*}{\rotatebox[origin=c]{90}{\textbf{Pi3}}}
& Original
& 100.00 & 21.28 & 0.62 & 0.19
& 100.00 & 20.72 & 0.58 & 0.25
& 100.00 & 23.72 & 0.75 & 0.16
& 100.00 & 23.96 & 0.74 & 0.19 \\
& PCA
& 96.23 & 18.42 & 0.54 & 0.32
& 94.10 & 19.23 & 0.58 & 0.30
& 89.34 & 22.35 & 0.72 & 0.19
& 89.18 & 20.62 & 0.64 & 0.30 \\
& Quantization
& 96.15 & 17.63 & 0.51 & 0.33
& 94.31 & 18.59 & 0.55 & 0.32
& 88.77 & 22.00 & 0.71 & 0.20
& 88.64 & 19.78 & 0.61 & 0.33 \\
& NinjaDesc
& 96.32 & 17.07 & 0.48 & 0.35
& 93.96 & 17.94 & 0.51 & 0.34
& 90.62 & 21.55 & 0.70 & 0.21
& 90.27 & 19.26 & 0.59 & 0.36 \\
& TrustCLIP
& 95.88 & 16.18 & 0.43 & 0.38
& 93.87 & 16.80 & 0.47 & 0.36
& 92.41 & 21.05 & 0.69 & 0.22
& 90.66 & 17.92 & 0.52 & 0.44 \\
& SimVQ
& 95.91 & 16.73 & 0.46 & 0.36
& 94.04 & 17.59 & 0.49 & 0.35
& 90.18 & 21.80 & 0.70 & 0.21
& 91.34 & 18.79 & 0.57 & 0.39 \\
& DiVeQ
& 95.75 & 16.33 & 0.45 & 0.36
& 94.20 & 17.19 & 0.49 & 0.36
& 91.73 & 21.25 & 0.69 & 0.22
& 91.12 & 18.06 & 0.53 & 0.43 \\
\rowcolor{black!8}
\cellcolor{white}
& \textbf{Ours}
& \bfseries 96.58 & \bfseries 15.04 & \bfseries 0.38 & \bfseries 0.43
& \bfseries 94.57 & \bfseries 15.89 & \bfseries 0.42 & \bfseries 0.42
& \bfseries 92.96 & \bfseries 20.80 & \bfseries 0.68 & \bfseries 0.23
& \bfseries 92.50 & \bfseries 17.40 & \bfseries 0.52 & \bfseries 0.45 \\
\midrule

\multirow[c]{8}{*}{\rotatebox[origin=c]{90}{\textbf{VGGT}}}
& Original
& 100.00 & 20.98 & 0.62 & 0.22
& 100.00 & 20.32 & 0.59 & 0.27
& 100.00 & 23.02 & 0.74 & 0.18
& 100.00 & 24.37 & 0.75 & 0.18 \\
& PCA
& 97.14 & 20.03 & 0.60 & 0.27
& 93.88 & 18.85 & 0.51 & 0.37
& 89.86 & 22.10 & 0.72 & 0.20
& 89.74 & 20.83 & 0.65 & 0.31 \\
& Quantization
& 96.21 & 19.16 & 0.57 & 0.28
& 93.59 & 18.20 & 0.49 & 0.39
& 89.12 & 21.75 & 0.71 & 0.21
& 89.06 & 20.04 & 0.62 & 0.34 \\
& NinjaDesc
& 96.29 & 18.46 & 0.53 & 0.30
& 94.65 & 17.65 & 0.45 & 0.42
& 90.47 & 21.20 & 0.69 & 0.22
& 90.41 & 19.48 & 0.59 & 0.36 \\
& TrustCLIP
& 96.64 & 17.69 & 0.49 & 0.33
& 93.56 & 16.55 & 0.42 & 0.44
& 92.18 & 20.65 & 0.68 & 0.24
& 91.57 & 18.55 & 0.55 & 0.41 \\
& SimVQ
& 96.14 & 18.20 & 0.52 & 0.31
& 93.91 & 17.08 & 0.43 & 0.43
& 90.93 & 21.35 & 0.70 & 0.22
& 91.03 & 19.06 & 0.58 & 0.38 \\
& DiVeQ
& 96.14 & 17.77 & 0.50 & 0.32
& 93.37 & 16.91 & 0.43 & 0.43
& 91.56 & 20.90 & 0.69 & 0.23
& 92.08 & 18.71 & 0.56 & 0.40 \\
\rowcolor{black!8}
\cellcolor{white}
& \textbf{Ours}
& \bfseries 97.05 & \bfseries 16.58 & \bfseries 0.44 & \bfseries 0.38
& \bfseries 94.32 & \bfseries 15.61 & \bfseries 0.36 & \bfseries 0.49
& \bfseries 92.74 & \bfseries 19.30 & \bfseries 0.67 & \bfseries 0.29
& \bfseries 93.04 & \bfseries 18.20 & \bfseries 0.54 & \bfseries 0.42 \\
\bottomrule
\end{tabularx}
\endgroup
\end{table*}

%% file: tables/table2_multi-geo.tex
\begin{table}[t]
\centering
\caption{\hy{\textbf{Geometry beyond the supervised tasks.}
Pose is trained with pose supervision only, and Pose+Depth adds depth supervision.
Adding depth supervision also improves point maps and correspondence, which are never supervised.}}
\label{tab:geometry_pose}

\begingroup
\fontsize{7}{8}\selectfont
\setlength{\tabcolsep}{1.2pt}
\setlength{\aboverulesep}{1pt}
\setlength{\belowrulesep}{1pt}
\renewcommand{\arraystretch}{0.94}
\sisetup{round-mode=places,round-pad=true,mode=text}

\begin{tabular*}{\columnwidth}{
@{\extracolsep{\fill}}lll
S[table-format=3.1,round-precision=1]
S[table-format=1.3,round-precision=3]
S[table-format=2.1,round-precision=1]
S[table-format=1.3,round-precision=3]
S[table-format=2.1,round-precision=1]
@{}}
\toprule
Dataset & Backbone & Method
& {Pose$\uparrow$} & {AbsRel$\downarrow$} & {$\delta_1\uparrow$}
& {nRMSE$\downarrow$} & {PCK@2\%$\uparrow$} \\
\midrule
\multirow[c]{6}{*}{\textbf{DL3DV}}
  & \multirow[c]{3}{*}{Pi3}
         & Original        & 100.00 & 0.02647 & 98.62 & 0.12938 & 96.78 \\
  &      & \hy{Pose}       &  96.58 & 0.04382 & 94.86 & 0.1542  & 92.64 \\
  &      & \hy{Pose+Depth} &  96.48 & 0.03756 & 96.73 & 0.1493  & 94.87 \\
\cmidrule(l){2-8}
  & \multirow[c]{3}{*}{VGGT}
         & Original        & 100.00 & 0.02963 & 98.14 & 0.13847 & 97.13 \\
  &      & \hy{Pose}       &  97.05 & 0.05418 & 93.72 & 0.1674  & 91.97 \\
  &      & \hy{Pose+Depth} &  96.31 & 0.04127 & 95.86 & 0.1602  & 94.26 \\
\midrule
\multirow[c]{6}{*}{\textbf{MegaDepth}}
  & \multirow[c]{3}{*}{Pi3}
         & Original        & 100.00 & 0.01924 & 99.18 & 0.12376 & 95.48 \\
  &      & \hy{Pose}       &  94.57 & 0.03683 & 94.72 & 0.1513  & 92.47 \\
  &      & \hy{Pose+Depth} &  94.63 & 0.02976 & 96.18 & 0.1432  & 94.13 \\
\cmidrule(l){2-8}
  & \multirow[c]{3}{*}{VGGT}
         & Original        & 100.00 & 0.02038 & 98.97 & 0.13426 & 96.72 \\
  &      & \hy{Pose}       &  94.32 & 0.04271 & 93.86 & 0.1651  & 91.56 \\
  &      & \hy{Pose+Depth} &  94.48 & 0.03592 & 95.43 & 0.1554  & 93.28 \\
\midrule
\multirow[c]{4}{*}{\textbf{SUN3D}}
  & \multirow[c]{2}{*}{Pi3}
         & Original        & 100.00 & 0.037446 & 98.01396 & 0.142523 & 93.28978 \\
  &      & \hy{Pose}       &  92.96 & 0.198953 & 83.10641 & 0.686757 & 81.67290 \\
\cmidrule(l){2-8}
  & \multirow[c]{2}{*}{VGGT}
         & Original        & 100.00 & 0.049845 & 96.53588 & 0.195600 & 86.98307 \\
  &      & \hy{Pose}       &  92.74 & 0.128834 & 89.50293 & 0.323657 & 83.85772 \\
\midrule
\multirow[c]{4}{*}{\textbf{ScanNet1500}}
  & \multirow[c]{2}{*}{Pi3}
         & Original        & 100.0 & 0.045 & 97.2 & 0.162 & 92.4 \\
  &      & \hy{Pose}       &  92.50 & 0.096 & 91.0 & 0.252 & 86.8 \\
\cmidrule(l){2-8}
  & \multirow[c]{2}{*}{VGGT}
         & Original        & 100.0 & 0.055 & 95.8 & 0.188 & 89.6 \\
  &      & \hy{Pose}       &  93.04 & 0.112 & 88.7 & 0.285 & 83.1 \\
\bottomrule
\end{tabular*}
\endgroup
\end{table}

%% file: tables/table3_multiview.tex
\begin{table}[t]
\centering
\caption{\hy{\textbf{Multi-view geometry.}
Our method works with multi-view backbones, and its accuracy stays stable from four to eight views.
Entries give 4/8-view results (\%).
Pose is relative to original model at the same view count.}}
\label{tab:multiview_geometry}

\begingroup
\fontsize{6.8}{7.4}\selectfont
\setlength{\tabcolsep}{1.2pt}
\setlength{\aboverulesep}{0.5pt}
\setlength{\belowrulesep}{0.5pt}
\renewcommand{\arraystretch}{1.00}

\begin{tabular*}{\columnwidth}{@{\extracolsep{\fill}}lllrrr@{}}
\toprule
Dataset & Backbone & Method
& Pose$\uparrow$ & $\delta_1\uparrow$ & PCK@2\%$\uparrow$ \\
\midrule
\multirow[c]{4}{*}{\textbf{DL3DV}}
  & \multirow[c]{2}{*}{Pi3}
         & Original       & 100.00/100.00 & 96.97/96.93 & 95.13/95.24 \\
  &      & \hy{Pose}       & 94.43/94.61   & 92.99/93.16 & 90.78/90.71 \\
\cmidrule(l){2-6}
  & \multirow[c]{2}{*}{VGGT}
         & Original       & 100.00/100.00 & 96.49/96.56 & 95.52/95.48 \\
  &      & \hy{Pose}       & 94.67/94.82   & 92.06/91.97 & 90.09/90.33 \\
\midrule
\multirow[c]{4}{*}{\textbf{MegaDepth}}
  & \multirow[c]{2}{*}{Pi3}
         & Original       & 100.00/100.00 & 97.51/97.54 & 93.89/93.83 \\
  &      & \hy{Pose}       & 92.46/92.38   & 92.81/93.03 & 90.76/90.89 \\
\cmidrule(l){2-6}
  & \multirow[c]{2}{*}{VGGT}
         & Original       & 100.00/100.00 & 97.33/97.31 & 95.11/95.23 \\
  &      & \hy{Pose}       & 92.32/92.49   & 91.94/92.11 & 89.88/89.79 \\
\bottomrule
\end{tabular*}
\endgroup
\end{table}

%% file: tables/table4_ablation.tex
\begin{table}[t]
\centering
\caption{\textbf{Privacy training and alignment on Pi3/DL3DV.}
(a) Training ablation; (b) baselines at similar pose retention to
Ours in (a). Identity denotes fixed identity alignment.
Reconstruction uses independently trained CNNs.}
\label{tab:repair_ablation}

\begingroup
\fontsize{7}{8}\selectfont
\setlength{\tabcolsep}{1.6pt}
\setlength{\aboverulesep}{1pt}
\setlength{\belowrulesep}{1pt}
\renewcommand{\arraystretch}{0.96}

\begin{tabularx}{\columnwidth}{@{}l>{\raggedright\arraybackslash}Xrrrr@{}}
\toprule
& Setting & Pose ret.\ (\%)$\uparrow$
& PSNR$\downarrow$ & W-SSIM$\downarrow$ & LPIPS$\uparrow$ \\
\midrule
(a) & Pose only, identity
    & 97.72 & 20.21 & 0.574 & 0.231 \\
    & Pose + privacy, identity
    & 91.12 & 15.92 & 0.391 & 0.426 \\
    & \textbf{Ours (privacy + alignment)}
    & 96.58 & 15.04 & 0.38 & 0.43 \\
    & Simultaneous (both modules)
    & 95.32 & 17.24 & 0.451 & 0.368 \\
\midrule
(b) & PCA
    & 96.23 & 18.42 & 0.54 & 0.32 \\
    & Quantization
    & 96.15 & 17.63 & 0.51 & 0.33 \\
    & TrustCLIP
    & 95.88 & 16.18 & 0.43 & 0.38 \\
\bottomrule
\end{tabularx}
\endgroup
\end{table}

%% file: tables/table5_attacker.tex
\begin{table}[t]
\centering
\caption{\textbf{Reconstruction attacks on Pi3/DL3DV.}
Entries are PSNR$\downarrow$ (dB) / W-SSIM$\downarrow$ / LPIPS$\uparrow$.
Single-view attackers are independently adapted.
A dash denotes an unreported result.}
\label{tab:adaptive_attack_analysis}

\begingroup
\fontsize{7}{8}\selectfont
\setlength{\tabcolsep}{1.6pt}
\setlength{\aboverulesep}{1pt}
\setlength{\belowrulesep}{1pt}
\renewcommand{\arraystretch}{0.96}

\begin{tabular*}{\columnwidth}{@{\extracolsep{\fill}}lccc@{}}
\toprule
& \multicolumn{2}{c}{(a) One view}
& (b) Four views \\
\cmidrule(lr){2-3}\cmidrule(l){4-4}
Release & CNN & RAE-L & MV-CNN \\
\midrule
Original
& 21.28/0.62/0.19 & 21.47/0.632/0.166 & 22.18/0.652/0.171 \\
TrustCLIP
& 16.18/0.43/0.38 & 17.49/0.461/0.339 & 18.36/0.498/0.307 \\
Pose only, identity
& 20.21/0.574/0.231 & 19.86/0.563/0.207 & --- \\
\textbf{Ours}
& 15.04/0.38/0.43 & 16.46/0.418/0.386 & 17.31/0.458/0.343 \\
\bottomrule
\end{tabular*}
\endgroup
\end{table}

%% file: sections/6_discussionandconclusion.tex
\section{Conclusion}
\label{sec:discussion_conclusion}

We show that the per-image tokens VGGT, Pi3, and Reloc3r share for
cross-view inference can reveal scene details, including readable
text and recognizable faces.
We introduce a two-stage token adaptation method that reduces
reconstruction leakage while keeping the geometric foundation
model frozen.
The first stage learns a quantized representation that limits
appearance reconstruction, and the second aligns the retained cues
with the frozen model to recover geometric accuracy.
Our token adaptation method gives a better privacy-utility tradeoff
compared to baseline methods, as we demonstrated in extensive
experiments.
On Pi3 with DL3DV, our method retains 96.6\% of the original AUC@20,
while reconstruction PSNR under independently trained CNN attacks
falls from 21.28 dB with original tokens to 15.04 dB with adapted tokens.
Our framework is not limited to two-view relative pose estimation
and also applies to multi-view inference and other geometric tasks
such as depth estimation and point map prediction.

%% file: sections/llm_statement.tex
\section*{LLM Usage Statement}
We used ChatGPT Codex to assist with writing the manuscript and implementing our research ideas in code.

%% file: sections/X_suppl.tex
\clearpage

\setcounter{section}{0}
\setcounter{subsection}{0}
\setcounter{figure}{0}
\setcounter{table}{0}

\renewcommand{\thesection}{\arabic{section}}
\renewcommand{\thesubsection}{\thesection.\arabic{subsection}}
\renewcommand{\thefigure}{A\arabic{figure}}
\renewcommand{\thetable}{A\arabic{table}}

\renewcommand{\theHsection}{supp.\arabic{section}}
\renewcommand{\theHfigure}{supp.\arabic{figure}}
\renewcommand{\theHtable}{supp.\arabic{table}}

\makeatletter
\setlength{\@fptop}{0pt}
\setlength{\@dblfptop}{0pt}
\makeatother

\twocolumn[{%
    \centering
    \Large\bfseries Supplementary Material\par
    \vspace{0.8em}
}]

\section{Experimental Protocol}
\label{sec:supp_experimental_protocol}

\subsection{Token Adaptation Module Implementation}
\label{sec:supp_adaptation_implementation}

Reloc3r, Pi3, and VGGT use the quantization and alignment
modules described in Tab.~\ref{tab:supp_adaptation_architecture}, with
separately trained weights for each backbone.

\paragraph{Training.}
For the default pose setup, we fit the quantization module to
reconstruct the original encoder tokens for 1,500 updates with
alignment fixed at identity. We then warm up the online attacker
for 1,000 updates with both adaptation modules frozen. After
warm-up, we set the privacy weight for each backbone using 16
training pairs. We divide the median pose gradient norm by the
median reconstruction gradient norm, both measured with respect
to the quantization parameters. This weight stays fixed in
Stage~1.

In Stage~1, five attacker updates precede each of the 40,000
quantization updates, with alignment fixed at identity. In
Stage~2, we freeze the entire quantization module and train only
alignment for 40,000 updates using the pose loss. Both stages
weight one image pair from DL3DV and one from MegaDepth equally
at each update. We use separate AdamW optimizers. For each
adaptation module, the learning rate is $10^{-4}$ for the first
24,000 updates and decays to $10^{-5}$ by a cosine schedule. The
attacker uses a constant learning rate of $10^{-4}$.

\paragraph{Online attacker.}
The online attacker is a CNN trained from scratch to reconstruct
an image from its adapted tokens. It projects the tokens to 256
channels and predicts RGB using residual blocks and two
upsampling stages. It minimizes mean $1-\mathrm{WindowSSIM}$ over
the unpadded image region. The independent CNN and RAE-L
attackers use the reconstruction loss in the main paper and do
not reuse the online attacker's weights.

\input{tables/tableA0}

\subsection{Data and Evaluation}

\paragraph{Datasets and splits.}
DL3DV and MegaDepth each provide 40K training, 4K development, and
4K test pairs, with no scene shared across splits. SUN3D and
ScanNet1500 are held out from token adaptation training. The
recorded pose evaluations use 4,000 SUN3D pairs and 1,500
ScanNet1500 pairs. On MegaDepth, we evaluate pose on the 4K test
pairs and dense geometry on a separate set of 128 pairs from 18
scenes with reference depth and camera parameters.

\paragraph{Image preprocessing.}
Reloc3r uses Lanczos to downsample and bicubic interpolation to
upsample before center cropping. For portrait images, it crops to
$512\times384$ and swaps the spatial axes to match the
$384\times512$ encoder input. Pi3 uses Lanczos to resize toward
255,000 pixels. In the padded setting, it uses bicubic interpolation
if the longer side still exceeds 518 pixels. VGGT resizes to a
width of 518 pixels and crops around the vertical center if the
height exceeds 518 pixels. When padding is used, Pi3 and VGGT
center each image separately on a white $518\times518$ canvas.

\paragraph{Evaluation.}
We remove padding from both the reconstruction and its reference
before computing reconstruction losses and W-SSIM. Without padding,
we use the entire processed image. For geometry, we map reference
coordinates to the processed image and exclude padding and, where
applicable, invalid depth. We match the predicted and reference
median depths for each image. We score point maps after a
positive-scale Sim(3) fit for each pair and method, and use the
unpadded target image diagonal for PCK@2\%.

\paragraph{Evaluation with four and eight views.}
In the recorded Pi3 and VGGT runs, we start from a test pair and
follow pair links within the same scene and split to collect eight
distinct images. We skip pairs with fewer than eight reachable
images. The four-view run uses the first four images, and both
runs score the same starting pair. Inputs are padded to
$518\times518$. We weight scenes equally when averaging dense
geometry scores and compute pose retention against the original
model at the same view count. Main-paper Table~6 uses a separate
protocol for reconstruction attacks.

\section{Baselines}
\label{sec:supp-baselines}

\paragraph{Baseline setup.}
The original model uses encoder tokens without adaptation. We fit PCA
on training tokens and apply scalar quantization to each coordinate.
The learned baselines process each image's tokens before the frozen
cross-view layers. The settings below describe the Reloc3r
implementations inspected for training on DL3DV and MegaDepth.

\paragraph{NinjaDesc.}
The NinjaDesc~\cite{DBLP:conf/cvpr/NgKLDYSIBMS22} encoder takes and
returns 1024 channels, with a hidden width of 256. We normalize the
inputs using training statistics and learn a scale and bias for the
output. We keep the batch normalization statistics fixed and disable
dropout. Pose loss replaces the original descriptor supervision.
The attacker uses RGB MAE and the VGG perceptual loss from NinjaDesc.

\paragraph{TrustCLIP.}
Our TrustCLIP~\cite{DBLP:conf/eccv/AthanasiouPYMSRHSST26} adaptation
uses a residual $1024\!\to\!512\!\to\!1024$ MLP with GELU, dropout
of $0.1$, and layer normalization. We initialize the linear weights
from Gaussian distributions with standard deviations of $0.01$ and
$0.001$, respectively, and set the biases to zero. A frozen RAE-L
attacker trained on original encoder tokens provides the
reconstruction error $0.5\,\mathrm{MSE}+0.5\,\mathrm{LPIPS}$, with
AlexNet features for LPIPS. In Stage~1, we subtract half of that
error from the pose loss. This adaptation does not use the original
CLIP or diffusion components.

\paragraph{SimVQ and DiVeQ.}
SimVQ~\cite{DBLP:conf/iccv/ZhuLXXX25} replaces scalar rounding in the
quantization module initialized with PCA. It splits the 256 channels
into 128 groups of two, with 64 entries per group. We fix the
randomly initialized codebooks and learn their linear projections.
Training uses the nearest entry, a straight-through gradient, and
the commitment loss from the legacy implementation with
$\beta=0.25$. We use no privacy loss. The main comparison also
includes DiVeQ~\cite{DBLP:conf/iclr/ValiBS26} as a vector quantization
baseline.

\begin{figure}[t]
    \centering
    \includegraphics[width=\columnwidth]{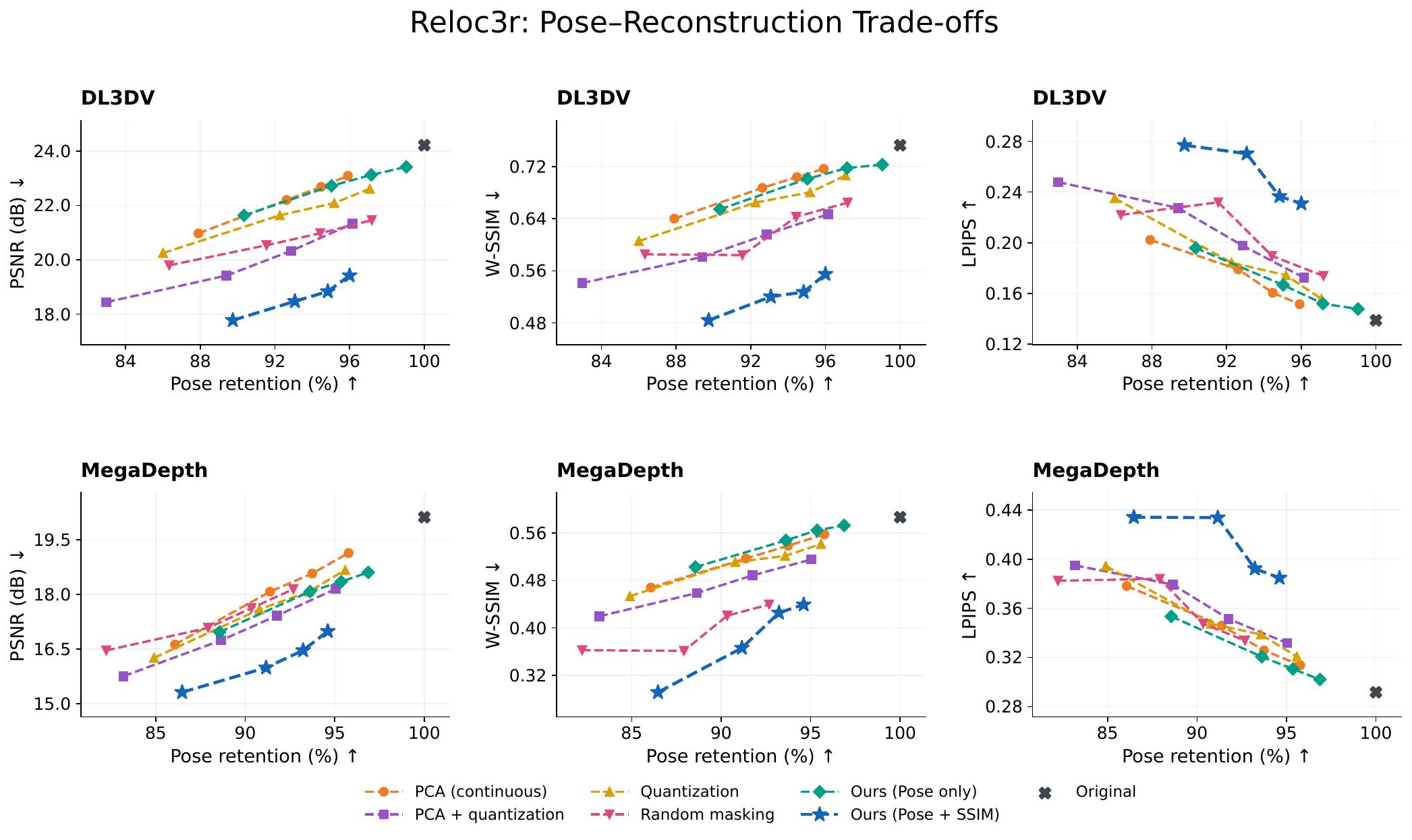}
    \caption{\textbf{Pose retention and reconstruction on Reloc3r.}
    The comparison covers DL3DV and MegaDepth. It includes PCA,
    PCA followed by quantization, scalar quantization, and random
    masking. We also show our method trained with pose supervision
    alone or with the privacy loss. The original model serves as
    the reference.}
    \label{fig:supp_reloc3r_compression_controls}
\end{figure}

\begin{figure}[t]
    \centering
    \includegraphics[width=\columnwidth]{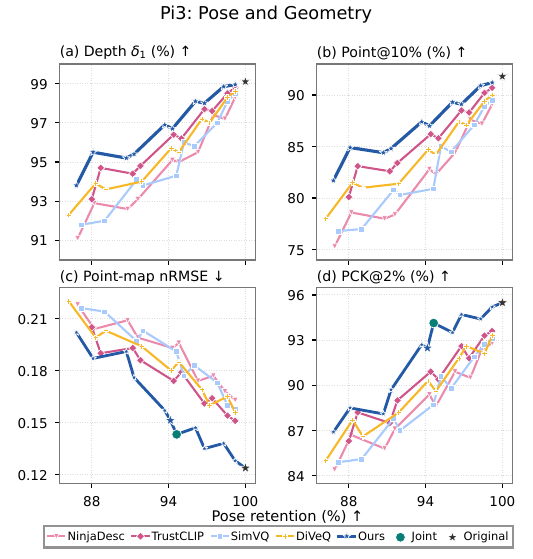}
    \caption{\textbf{Comparison of pose retention and geometry on Pi3.}
    The panels show depth $\delta_1$, Point@10\%, nRMSE for point maps,
    and PCK@2\% against pose retention.}
    \label{fig:supp_pi3_pose_geometry}
\end{figure}

\paragraph{Alignment training.}
The inspected NinjaDesc, TrustCLIP, and SimVQ runs use 40,000 updates
in each stage. NinjaDesc and SimVQ keep alignment fixed in Stage~1.
TrustCLIP trains its projection and alignment together. In Stage~2,
we freeze the token transformation and train only the alignment
module from Sec.~\ref{sec:supp_adaptation_implementation} using
pose loss.

We average the losses from one DL3DV pair and one MegaDepth pair
per update. The optimizers for token adaptation use AdamW with
zero weight decay. We clip gradient norms to 1. The learning rate
is $10^{-4}$ for the first 24,000 updates of each stage, then
decays to $10^{-5}$ over 16,000 updates using a cosine schedule.
NinjaDesc uses 1,500 updates to reconstruct the original tokens
before training the online attacker for 1,000 updates. In Stage~1,
five attacker updates precede each update to the token
transformation. We set the privacy weight using 16 training pairs.
TrustCLIP and SimVQ skip both preparation steps.

\paragraph{Qualitative comparison.}
The inspected DISCO adaptation maps 1024 channels to 256 through
a convolutional layer. It uses a pruning ratio of $0.5$ and MSE
for reconstruction. The qualitative reconstruction comparison in Fig.~\ref{fig:reconstruction_comparison} of the main paper
uses DISCO at strength 3 and our method at strength 2, with RAE-L as
the online attacker for our method.

\paragraph{Varying the privacy weight.}
For Reloc3r, we compare training with pose supervision alone
against training that also uses the privacy loss. We measure pose
retention and reconstruction quality using tokens from the same
trained model for each setting. Fig~\ref{fig:supp_reloc3r_compression_controls} compares pose and reconstruction quality on datasets for Reloc3r trained
with and without the privacy loss.

Fig.~\ref{fig:supp_pi3_pose_geometry} shows how depth,
point-map accuracy, and dense correspondence can be compared
at different levels of pose retentions for Pi3.

%
%

%

\section{Evaluation of Reconstruction Attack}
\label{sec:supp-attacks}

\subsection{Implementation Details}
\label{sec:supp_reconstruction_attack_protocol}

\paragraph{Data and training.}
DL3DV and MegaDepth each provide 2,048 training images, 512
development images, and 512 test images. No scene appears in more
than one split within either dataset. We freeze each model and train
a separate attacker on the tokens received by the server. For
reconstruction from one view, the attacker receives the target
image's tokens and the size of its token grid. The source image
is used as a training target and is not given to the attacker at
test time.

We train for 192 epochs using one image from each dataset per
update, with equal weight. We use AdamW with a learning rate of
$10^{-4}$, weight decay of $0.01$, and a gradient norm limit of 1.
We test each attacker separately on the two datasets. For Table~\ref{tab:adaptive_attack_analysis} of the main paper, the CNN reconstructs the target
image from its tokens and those of three neighboring views.
The one-view and four-view tests use the same target images and
model checkpoints.

\paragraph{Loss and initialization.}
CNN and RAE-L use the reconstruction loss in the main paper.
The weights for MAE, LPIPS, and the gradient loss are $1$, $0.2$,
and $0.1$, respectively. LPIPS uses AlexNet features. We train
CNN and RAE-L attacks on original encoder tokens from scratch.
For tokens from the pose-only and privacy-trained models, we also
test RAE-L initialized from the corresponding attack on original
tokens. These runs train for 192 additional epochs and do not
reuse weights from the online attacker.

\paragraph{Model selection.}
On the development set, we average W-SSIM over images within each
scene, then over scenes within each dataset. We give DL3DV and
MegaDepth equal weight when combining their scores. We select
the checkpoint with the highest score and report all three test
metrics from that checkpoint.

\paragraph{Reconstruction across decoder layers.}
For the Reloc3r analysis on DL3DV, the main paper reads out tokens
before cross-view interaction, after blocks 2, 4, 6, 8, 9, and 10,
and after block 12 with final normalization. The protocol trains
a separate CNN for 192 epochs for each readout, with the geometric
model and adaptation modules frozen. Each CNN receives only the
target image's tokens. This is separate from the reconstruction
tests on tokens sent to the server.

\subsection{Comparison of Reconstruction Attackers}

Table~\ref{tab:p1_external_attackers} compares external attackers
on original Reloc3r encoder tokens. This experiment uses 216 images
from ScanNet, MegaDepth, and 7Scenes. It is separate from the DL3DV
comparison in Table~1 of the main paper.

\begin{table}[t]
\centering
\caption{\textbf{External attackers on original Reloc3r tokens.}
All methods use the same 216 test images, with 72 from each dataset.
PSNR is in dB.}
\label{tab:p1_external_attackers}
\begingroup
\footnotesize
\setlength{\tabcolsep}{3pt}
\begin{tabular*}{\columnwidth}{@{\extracolsep{\fill}}lrrr@{}}
\toprule
Attacker & PSNR & W-SSIM & LPIPS \\
\midrule
DPS          & 10.871 & 0.2693 & 0.7408 \\
RAE decoder  & 17.493 & 0.4837 & 0.2905 \\
RAE-DiT H/XL & 17.489 & 0.4839 & 0.2906 \\
MAR-B        & 21.144 & 0.7086 & 0.1756 \\
DC-AR        & 18.336 & 0.4996 & 0.4106 \\
SiT + REPA   & 21.954 & 0.7311 & 0.2823 \\
\bottomrule
\end{tabular*}
\endgroup
\end{table}

\subsection{Longer Attacker Training}
\label{sec:supp-attack-budget}

Table~\ref{tab:attack_budget} compares RAE-L training for up to
48, 96, and 192 epochs on fixed Pi3 token representations. All
runs start from scratch and use the same DL3DV test images.
For each budget, we select the checkpoint with the highest
development score up to that epoch. Two budgets can therefore
select the same checkpoint.

\begin{table}[t]
\centering
\caption{\textbf{RAE-L training budgets on Pi3/DL3DV.}
All attacks in this table are trained from scratch.
For each budget, we select the epoch with the highest development
W-SSIM within that budget and report all three test metrics from
the selected checkpoint. Budget and Selected are in epochs.
PSNR is in dB. The RAE-L results in Table~\ref{tab:adaptive_attack_analysis} for Pose only, identity and Ours
use attackers initialized from the corresponding attack on original
tokens and trained for 192 additional epochs.}
\label{tab:attack_budget}
\begingroup
\footnotesize
\setlength{\tabcolsep}{2.5pt}
\begin{tabular*}{\columnwidth}{@{\extracolsep{\fill}}lrrrrr@{}}
\toprule
Tokens & Budget & Selected & PSNR & W-SSIM & LPIPS \\
\midrule
Original  &  48 &  47 & 21.35 & 0.6199 & 0.1581 \\
          &  96 &  90 & 21.57 & 0.6330 & 0.1621 \\
          & 192 & 136 & 21.47 & 0.6321 & 0.1663 \\
\midrule
Pose only &  48 &  46 & 20.07 & 0.5770 & 0.1903 \\
          &  96 &  84 & 20.22 & 0.5822 & 0.1946 \\
          & 192 &  84 & 20.22 & 0.5822 & 0.1946 \\
\midrule
Ours      &  48 &  46 & 13.12 & 0.2868 & 0.4421 \\
          &  96 &  68 & 12.91 & 0.2902 & 0.4614 \\
          & 192 &  99 & 12.68 & 0.2912 & 0.4944 \\
\bottomrule
\end{tabular*}
\endgroup
\end{table}

\subsection{Attack Architectures}
\label{sec:supp-rae-dit}

\paragraph{CNN.}
The CNN normalizes each token and projects it from 1024 to 256
channels. It arranges the projected tokens in their image grid
and applies four residual blocks. Two stages of bilinear
upsampling reduce the width to 128 and then 64 channels, with
two residual blocks at each width. A final convolution predicts
RGB, which we resize to the input image size before applying
a sigmoid.

\paragraph{RAE-L.}
RAE-L projects tokens to 768 channels and adds fixed sinusoidal
position embeddings for the two axes of the token grid. A
transformer with 12 layers and 12 attention heads processes the
tokens. A linear layer predicts one RGB patch per token. The
patches are $16\times16$ for Reloc3r and $14\times14$ for Pi3
and VGGT. We arrange the patches in the image grid and apply
a sigmoid to the output.

\paragraph{RAE-DiT.}
In the 216-image comparison, a trained bridge maps original
Reloc3r encoder tokens to RAE latents. The decoder control maps
these latents directly to RGB. RAE-DiT~\cite{DBLP:conf/iclr/ZhengMTX26}
uses the same bridge and refines the latents with a frozen DiT
before decoding.

%
%
%

\section{Additional Qualitative Examples}
\label{sec:supp-qualitative}

\begin{figure}[tp]
    \centering
    \includegraphics[width=\columnwidth]{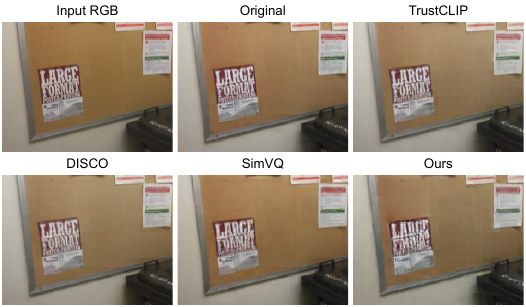}\par\vspace{6pt}
    \includegraphics[width=\columnwidth]{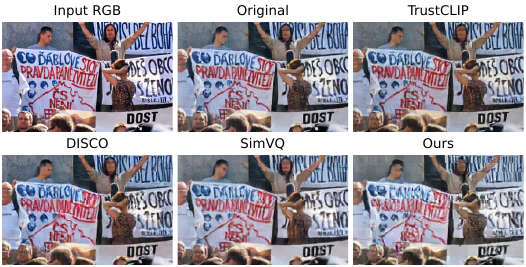}\par\vspace{6pt}
    \includegraphics[width=\columnwidth]{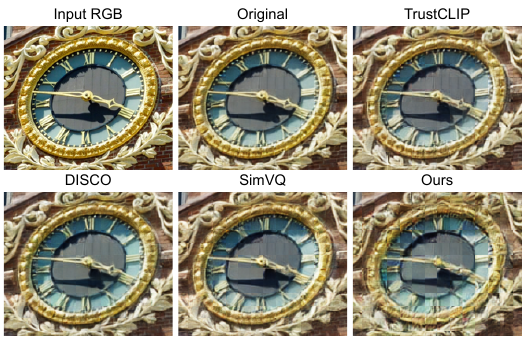}

    \caption{\textbf{Reconstructions of text and architectural details.}
From top to bottom: a ScanNet1500 poster, a MegaDepth protest
banner, and a MegaDepth facade clock.}
    \label{fig:supp_text_reconstructions}
    \label{fig:supp_building_reconstructions}
\end{figure}

\begin{figure}[tp]
  \centering
  \includegraphics[width=\columnwidth]{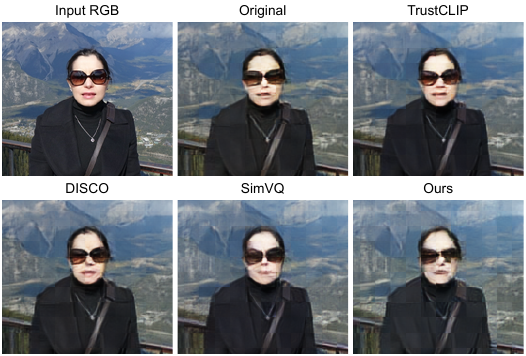}\par\vspace{6pt}
  \includegraphics[width=\columnwidth]{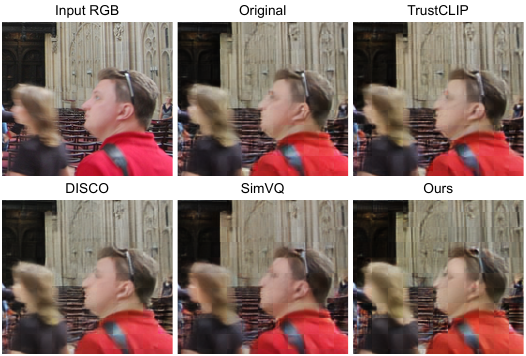}
  \caption{\textbf{Face reconstruction.}
  An overlook portrait (top) and a church side profile (bottom) from
  MegaDepth. Each example shows the input RGB and five RAE-L
  reconstructions from Reloc3r tokens, all with the same crop.}
  \label{fig:supp_face_reconstructions}
\end{figure}

\paragraph{Text and scene details.}
In the first two examples in Fig.~\ref{fig:supp_text_reconstructions},
some large letters remain visible in the reconstructions from our
adapted tokens, although individual strokes are less distinct.

\begin{figure}[hptb]
  \centering
  \includegraphics[width=\columnwidth]{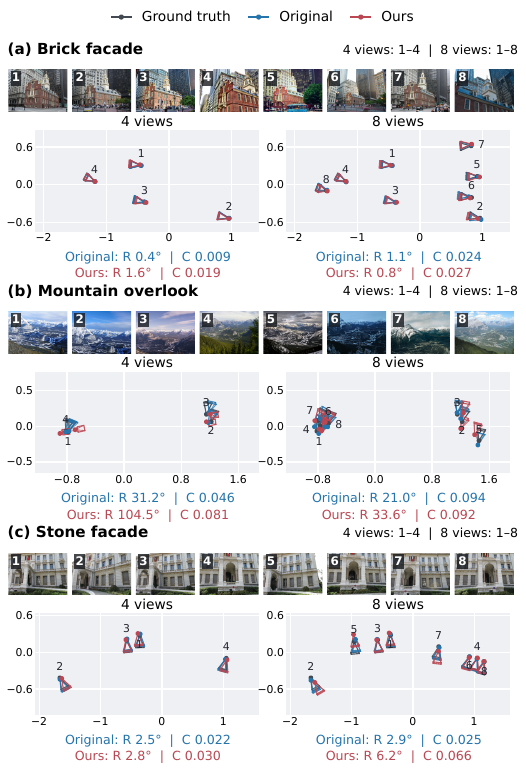}
  \caption{\textbf{Multi-view camera poses on Pi3/MegaDepth.}
  The 4-view setting uses views 1--4 of the 8-view set.
  For each method and view count, we align the predicted camera centers
  to ground truth with a Sim(3) transform, then we plot the aligned poses on
  the same ground-truth plane for each scene.
  $R$ is the mean rotation error after alignment.
  $C$ is the camera-center RMSE normalized by the RMS radius of the
  8 reference camera centers.}
  \label{fig:supp_multiview_pose}
\end{figure}

\paragraph{Face reconstruction.}
The sunglasses in the overlook example and the side profile in the
church example remain visible (Fig.~\ref{fig:supp_face_reconstructions}).
The outline of the mouth is less distinct in the reconstructed
profile.
\paragraph{Multi-view pose.}
In Fig.~\ref{fig:supp_multiview_pose}, both methods recover similar
camera layouts for the two facades. For the stone facade, $C$ for our method increases from
0.030 to 0.066. At the mountain overlook, the nearly collinear camera
centers make the fitted global rotation sensitive to small position
errors. For our method with four views, the aligned rotation error is
$104.5^\circ$, while the mean pairwise relative rotation error is $0.87^\circ$.

\begin{figure}[hpbt]
    \centering
    \includegraphics[width=\columnwidth]{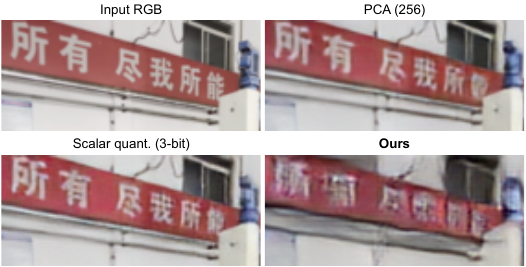}
    \caption{\textbf{Text reconstruction with simple compression baselines.}
    From top left, clockwise: input RGB, PCA with 256 components,
    Ours, and 3-bit scalar quantization. All panels show the same crop.
    This example comes from a separate Reloc3r experiment on DL3DV
    and does not visualize the results in Table~2 of the main paper.}
    \label{fig:supp_naive_large_text}
\end{figure}

\paragraph{Simple compression baselines.}
Several large characters remain readable after PCA or scalar
quantization (Fig.~\ref{fig:supp_naive_large_text}). The sign
remains visible in the reconstruction from our adapted tokens,
but individual strokes are harder to distinguish.

\begin{figure}[t]
    \centering
    \includegraphics[width=\columnwidth]{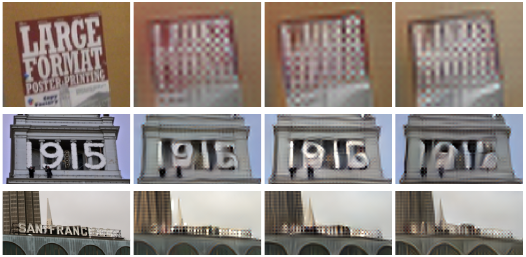}
    \caption{Text reconstruction at different privacy weights for our method.
    From top to bottom: Reloc3r on ScanNet1500, Pi3 on MegaDepth,
    and VGGT on MegaDepth. Each row shows the input RGB followed by
    CNN reconstructions at privacy weight multipliers of $1$, $2$,
    and $4$ for Reloc3r and $0.3$, $1$, and $3$ for Pi3 and VGGT.
    All panels in a row use the same crop.}
    \label{fig:supp_privacy_weight_text}
\end{figure}

\paragraph{Reconstruction at different privacy weights.}
Fig.~\ref{fig:supp_privacy_weight_text} shows that the poster layout
and the rooftop sign remain recognizable even when individual letters
are difficult to read. The large clock-tower digit shapes are distorted at
the highest weight shown.

\begin{figure*}[t]
    \centering
    \includegraphics[width=\textwidth]{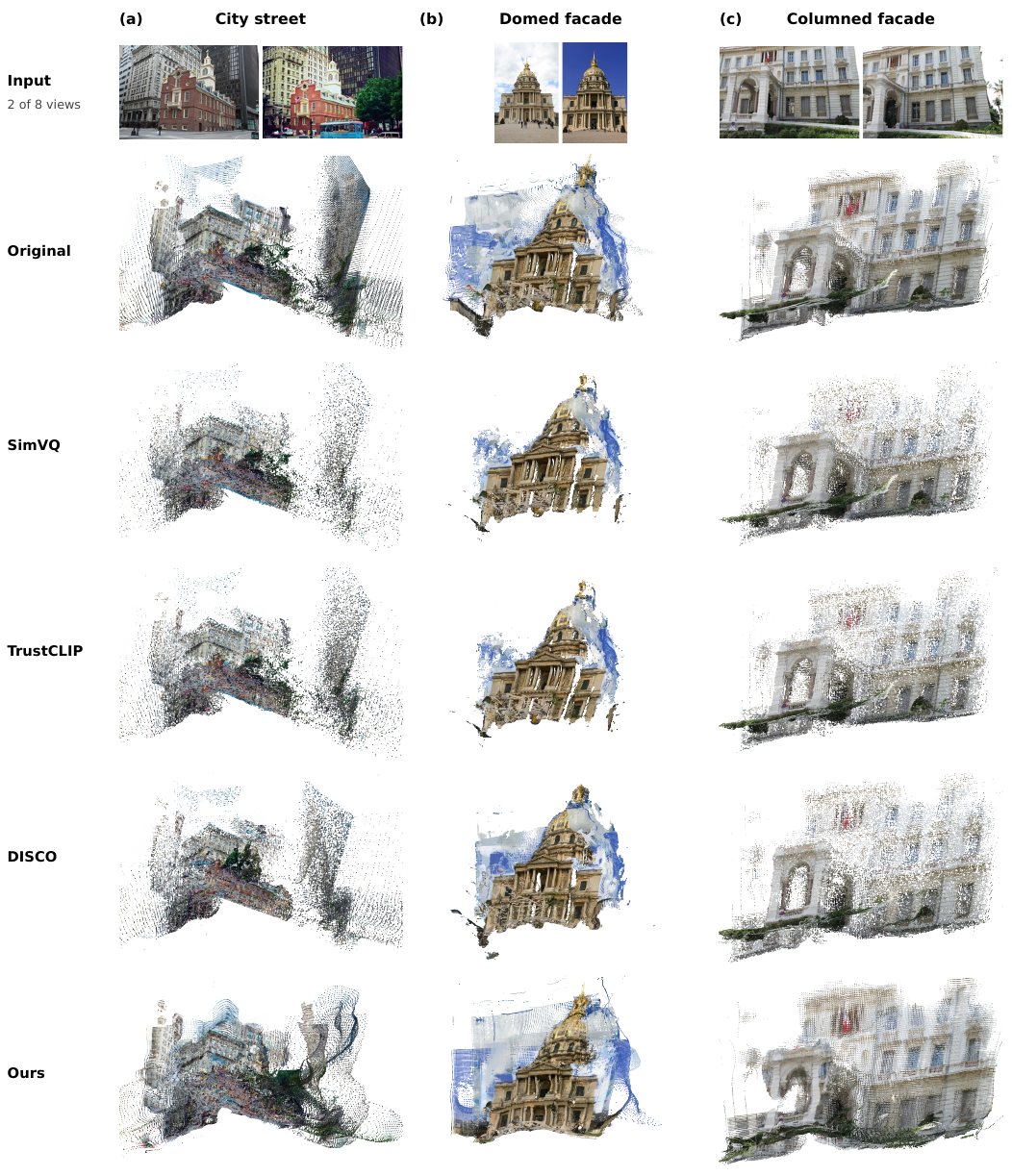}
    \caption{\textbf{VGGT point clouds on MegaDepth.}
    Original, baselines, and Ours use the same eight images per scene, two of which
    are shown in the top row. Each pair of point clouds is rendered
    from the same viewpoint after matching the median depth of the
    first view for display. Point colors come from the input images.}
    \label{fig:supp_vggt_pointclouds}
\end{figure*}

\paragraph{VGGT point clouds.}
The point clouds in Fig.~\ref{fig:supp_vggt_pointclouds} show which
scene structures remain visible after token adaptation. The arches,
columns, and window layout remain recognizable in the building facade
(c). Parts of the street scene (a) are distorted, and the shape of the
facade (b) differs more visibly from that of the original model.

%% file: tables/tableA0.tex
\begin{table}[t]
\centering
\caption{Token adaptation modules.
Reloc3r, Pi3, and VGGT use the same architecture with separate
weights.}
\label{tab:supp_adaptation_architecture}

\begingroup
\fontsize{7.2}{8.4}\selectfont
\setlength{\tabcolsep}{2pt}
\renewcommand{\arraystretch}{1.02}

\begin{tabularx}{\columnwidth}{
@{}l c >{\raggedright\arraybackslash}X@{}
}
\toprule
Operation & Channels & Details \\
\midrule
\multicolumn{3}{@{}l}{\textit{Latent-space Quantization module}} \\
Centering
& 1024
& Subtract the fixed mean of the training tokens. \\
Linear
& $1024\to256$
& No bias. PCA initialization. \\
Layer normalization
& 256
& Affine parameters start at scale 1 and bias 0. \\
Linear + GELU
& $256\to256$
& With bias. PyTorch defaults. \\
Linear
& $256\to256$
& Weights and bias start at zero. \\
Residual addition
& 256
& Add $0.1$ times the branch output to the projected token. \\
Scale and clip
& 256
& Divide by the fixed channel scales and clip to $[-1,1]$. \\
Quantization
& 256
& Round to eight evenly spaced levels. \\
Rescaling
& 256
& Multiply by the same channel scales. \\
Linear
& $256\to1024$
& PCA initialization. The bias starts at the training mean. \\
\midrule
\multicolumn{3}{@{}l}{\textit{Alignment module}} \\
Layer normalization
& 1024
& No affine parameters. \\
Linear + GELU
& $1024\to128$
& With bias. PyTorch defaults. \\
Linear
& $128\to1024$
& Weights and bias start at zero. \\
Residual addition
& 1024
& Add the branch output to the expanded quantized token. \\
\bottomrule
\end{tabularx}
\endgroup
\end{table}

%% file: main.bib
@String(CVPR= {IEEE Conf. Comput. Vis. Pattern Recog.})

@String(ICCV= {Int. Conf. Comput. Vis.})

@String(ECCV= {Eur. Conf. Comput. Vis.})

@String(ICLR = {Int. Conf. Learn. Represent.})

@String(AAAI = {AAAI})

@String(CVPR  = {CVPR})

@String(ICCV  = {ICCV})

@String(ECCV  = {ECCV})

@String(ICLR  = {ICLR})

@inproceedings{DBLP:conf/cvpr/MahendranV15,
  author       = {Aravindh Mahendran and
                  Andrea Vedaldi},
  title        = {Understanding deep image representations by inverting them},
  booktitle    = {{IEEE} Conference on Computer Vision and Pattern Recognition, {CVPR}
                  2015, Boston, MA, USA, June 7-12, 2015},
  pages        = {5188--5196},
  publisher    = {{IEEE} Computer Society},
  year         = {2015},
  url          = {https://doi.org/10.1109/CVPR.2015.7299155},
  doi          = {10.1109/CVPR.2015.7299155},
  bibsource    = {dblp computer science bibliography, https://dblp.org}
}

@inproceedings{DBLP:conf/eccv/WuWWJ18,
  author       = {Zhenyu Wu and
                  Zhangyang Wang and
                  Zhaowen Wang and
                  Hailin Jin},
  editor       = {Vittorio Ferrari and
                  Martial Hebert and
                  Cristian Sminchisescu and
                  Yair Weiss},
  title        = {Towards Privacy-Preserving Visual Recognition via Adversarial Training:
                  {A} Pilot Study},
  booktitle    = {Computer Vision - {ECCV} 2018 - 15th European Conference, Munich,
                  Germany, September 8-14, 2018, Proceedings, Part {XVI}},
  series       = {Lecture Notes in Computer Science},
  volume       = {11220},
  pages        = {627--645},
  publisher    = {Springer},
  year         = {2018},
  url          = {https://doi.org/10.1007/978-3-030-01270-0\_37},
  doi          = {10.1007/978-3-030-01270-0\_37},
  bibsource    = {dblp computer science bibliography, https://dblp.org}
}

@inproceedings{DBLP:conf/cvpr/SpecialeSKSP19,
  author       = {Pablo Speciale and
                  Johannes L. Sch{\"{o}}nberger and
                  Sing Bing Kang and
                  Sudipta N. Sinha and
                  Marc Pollefeys},
  title        = {Privacy Preserving Image-Based Localization},
  booktitle    = {{IEEE} Conference on Computer Vision and Pattern Recognition, {CVPR}
                  2019, Long Beach, CA, USA, June 16-20, 2019},
  pages        = {5493--5503},
  publisher    = {Computer Vision Foundation / {IEEE}},
  year         = {2019},
  url          = {http://openaccess.thecvf.com/content\_CVPR\_2019/html/Speciale\_Privacy\_Preserving\_Image-Based\_Localization\_CVPR\_2019\_paper.html},
  doi          = {10.1109/CVPR.2019.00564},
  bibsource    = {dblp computer science bibliography, https://dblp.org}
}

@inproceedings{DBLP:conf/aaai/XiaoTSC020,
  author       = {Taihong Xiao and
                  Yi{-}Hsuan Tsai and
                  Kihyuk Sohn and
                  Manmohan Chandraker and
                  Ming{-}Hsuan Yang},
  title        = {Adversarial Learning of Privacy-Preserving and Task-Oriented Representations},
  booktitle    = {The Thirty-Fourth {AAAI} Conference on Artificial Intelligence, {AAAI}
                  2020, The Thirty-Second Innovative Applications of Artificial Intelligence
                  Conference, {IAAI} 2020, The Tenth {AAAI} Symposium on Educational
                  Advances in Artificial Intelligence, {EAAI} 2020, New York, NY, USA,
                  February 7-12, 2020},
  pages        = {12434--12441},
  publisher    = {{AAAI} Press},
  year         = {2020},
  url          = {https://doi.org/10.1609/aaai.v34i07.6930},
  doi          = {10.1609/AAAI.V34I07.6930},
  bibsource    = {dblp computer science bibliography, https://dblp.org}
}

@inproceedings{DBLP:conf/cvpr/DusmanuSSP21,
  author       = {Mihai Dusmanu and
                  Johannes L. Sch{\"{o}}nberger and
                  Sudipta N. Sinha and
                  Marc Pollefeys},
  title        = {Privacy-Preserving Image Features via Adversarial Affine Subspace
                  Embeddings},
  booktitle    = {{IEEE} Conference on Computer Vision and Pattern Recognition, {CVPR}
                  2021, virtual, June 19-25, 2021},
  pages        = {14267--14277},
  publisher    = {Computer Vision Foundation / {IEEE}},
  year         = {2021},
  url          = {https://openaccess.thecvf.com/content/CVPR2021/html/Dusmanu\_Privacy-Preserving\_Image\_Features\_via\_Adversarial\_Affine\_Subspace\_Embeddings\_CVPR\_2021\_paper.html},
  doi          = {10.1109/CVPR46437.2021.01404},
  bibsource    = {dblp computer science bibliography, https://dblp.org}
}

@inproceedings{DBLP:conf/cvpr/WangZFDS25,
  author       = {Xudong Wang and
                  Xingyi Zhou and
                  Alireza Fathi and
                  Trevor Darrell and
                  Cordelia Schmid},
  title        = {Visual Lexicon: Rich Image Features in Language Space},
  booktitle    = {{IEEE/CVF} Conference on Computer Vision and Pattern Recognition,
                  {CVPR} 2025, Nashville, TN, USA, June 11-15, 2025},
  pages        = {19736--19747},
  publisher    = {Computer Vision Foundation / {IEEE}},
  year         = {2025},
  url          = {https://openaccess.thecvf.com/content/CVPR2025/html/Wang\_Visual\_Lexicon\_Rich\_Image\_Features\_in\_Language\_Space\_CVPR\_2025\_paper.html},
  doi          = {10.1109/CVPR52734.2025.01838},
  bibsource    = {dblp computer science bibliography, https://dblp.org}
}

@inproceedings{DBLP:conf/iccv/PittalugaZ23,
  author       = {Francesco Pittaluga and
                  Bingbing Zhuang},
  title        = {LDP-Feat: Image Features with Local Differential Privacy},
  booktitle    = {{IEEE/CVF} International Conference on Computer Vision, {ICCV} 2023,
                  Paris, France, October 1-6, 2023},
  pages        = {17534--17544},
  publisher    = {{IEEE}},
  year         = {2023},
  url          = {https://doi.org/10.1109/ICCV51070.2023.01612},
  doi          = {10.1109/ICCV51070.2023.01612},
  bibsource    = {dblp computer science bibliography, https://dblp.org}
}

@article{DBLP:journals/corr/abs-2508-18971,
  author       = {Maxime Pietrantoni and
                  Martin Humenberger and
                  Torsten Sattler and
                  Gabriela Csurka},
  title        = {Can we make NeRF-based visual localization privacy-preserving?},
  journal      = {CoRR},
  volume       = {abs/2508.18971},
  year         = {2025},
  url          = {https://doi.org/10.48550/arXiv.2508.18971},
  doi          = {10.48550/ARXIV.2508.18971},
  eprinttype   = {arXiv},
  eprint       = {2508.18971},
  bibsource    = {dblp computer science bibliography, https://dblp.org}
}

@article{DBLP:journals/tip/KimKZWKMW25,
  author       = {Junho Kim and
                  Young Min Kim and
                  Ramzi Zahreddine and
                  Weston A. Welge and
                  Gurunandan Krishnan and
                  Sizhuo Ma and
                  Jian Wang},
  title        = {Privacy-Preserving Visual Localization With Event Cameras},
  journal      = {{IEEE} Trans. Image Process.},
  volume       = {34},
  pages        = {6215--6230},
  year         = {2025},
  url          = {https://doi.org/10.1109/TIP.2025.3607640},
  doi          = {10.1109/TIP.2025.3607640},
  bibsource    = {dblp computer science bibliography, https://dblp.org}
}

@inproceedings{DBLP:conf/cvpr/NgKLDYSIBMS22,
  author       = {Tony Ng and
                  Hyo Jin Kim and
                  Vincent T. Lee and
                  Daniel DeTone and
                  Tsun{-}Yi Yang and
                  Tianwei Shen and
                  Eddy Ilg and
                  Vassileios Balntas and
                  Krystian Mikolajczyk and
                  Chris Sweeney},
  title        = {NinjaDesc: Content-Concealing Visual Descriptors via Adversarial Learning},
  booktitle    = {{IEEE/CVF} Conference on Computer Vision and Pattern Recognition,
                  {CVPR} 2022, New Orleans, LA, USA, June 18-24, 2022},
  pages        = {12787--12797},
  publisher    = {{IEEE}},
  year         = {2022},
  url          = {https://doi.org/10.1109/CVPR52688.2022.01246},
  doi          = {10.1109/CVPR52688.2022.01246},
  bibsource    = {dblp computer science bibliography, https://dblp.org}
}

@inproceedings{DBLP:conf/cvpr/ChelaniSKK23,
  author       = {Kunal Chelani and
                  Torsten Sattler and
                  Fredrik Kahl and
                  Zuzana Kukelova},
  title        = {Privacy-Preserving Representations are not Enough: Recovering Scene
                  Content from Camera Poses},
  booktitle    = {{IEEE/CVF} Conference on Computer Vision and Pattern Recognition,
                  {CVPR} 2023, Vancouver, BC, Canada, June 17-24, 2023},
  pages        = {13132--13141},
  publisher    = {{IEEE}},
  year         = {2023},
  url          = {https://doi.org/10.1109/CVPR52729.2023.01262},
  doi          = {10.1109/CVPR52729.2023.01262},
  bibsource    = {dblp computer science bibliography, https://dblp.org}
}

@inproceedings{DBLP:conf/iccv/PanSLP23,
  author       = {Linfei Pan and
                  Johannes L. Sch{\"{o}}nberger and
                  Viktor Larsson and
                  Marc Pollefeys},
  title        = {Privacy Preserving Localization via Coordinate Permutations},
  booktitle    = {{IEEE/CVF} International Conference on Computer Vision, {ICCV} 2023,
                  Paris, France, October 1-6, 2023},
  pages        = {18128--18137},
  publisher    = {{IEEE}},
  year         = {2023},
  url          = {https://doi.org/10.1109/ICCV51070.2023.01666},
  doi          = {10.1109/ICCV51070.2023.01666},
  bibsource    = {dblp computer science bibliography, https://dblp.org}
}

@inproceedings{DBLP:conf/eccv/PietrantoniSC26,
  author       = {Maxime Pietrantoni and
                  Torsten Sattler and
                  Gabriela Csurka},
  editor       = {Paolo Favaro and
                  Zuzana Kukelova and
                  Atsuto Maki and
                  Anna Rohrbach and
                  Konrad Schindler and
                  Federico Tombari},
  title        = {Vulnerability of Privacy-Preserving Visual Localization Methods Against
                  Diffusion-Based Attacks},
  booktitle    = {Computer Vision - {ECCV} 2026 - 19th European Conference, Malm{\"{o}},
                  Sweden, September 8-12, 2026, Proceedings, Part {LXI}},
  series       = {Lecture Notes in Computer Science},
  volume       = {17061},
  pages        = {492--510},
  publisher    = {Springer},
  year         = {2026},
  url          = {https://doi.org/10.1007/978-3-032-37095-2\_27},
  doi          = {10.1007/978-3-032-37095-2\_27},
  bibsource    = {dblp computer science bibliography, https://dblp.org}
}

@inproceedings{DBLP:conf/3dim/ChelaniBKSK25,
  author       = {Kunal Chelani and
                  Assia Benbihi and
                  Fredrik Kahl and
                  Torsten Sattler and
                  Zuzana Kukelova},
  title        = {Obfuscation Based Privacy Preserving Representations Are Recoverable
                  Using Neighborhood Information},
  booktitle    = {International Conference on 3D Vision, 3DV 2025, Singapore, March
                  25-28, 2025},
  pages        = {189--199},
  publisher    = {{IEEE}},
  year         = {2025},
  url          = {https://doi.org/10.1109/3DV66043.2025.00023},
  doi          = {10.1109/3DV66043.2025.00023},
  bibsource    = {dblp computer science bibliography, https://dblp.org}
}

@inproceedings{DBLP:conf/cvpr/PietrantoniCS25,
  author       = {Maxime Pietrantoni and
                  Gabriela Csurka and
                  Torsten Sattler},
  title        = {Gaussian Splatting Feature Fields for (Privacy-Preserving) Visual
                  Localization},
  booktitle    = {{IEEE/CVF} Conference on Computer Vision and Pattern Recognition,
                  {CVPR} 2025, Nashville, TN, USA, June 11-15, 2025},
  pages        = {1082--1092},
  publisher    = {Computer Vision Foundation / {IEEE}},
  year         = {2025},
  url          = {https://openaccess.thecvf.com/content/CVPR2025/html/Pietrantoni\_Gaussian\_Splatting\_Feature\_Fields\_for\_Privacy-Preserving\_Visual\_Localization\_CVPR\_2025\_paper.html},
  doi          = {10.1109/CVPR52734.2025.00109},
  bibsource    = {dblp computer science bibliography, https://dblp.org}
}

@inproceedings{DBLP:conf/eccv/AthanasiouPYMSRHSST26,
  author       = {Nikos Athanasiou and
                  Ilia A. Petrov and
                  Angela Yao and
                  Shugao Ma and
                  Eric Sauser and
                  Edoardo Remelli and
                  Shreyas Hampali and
                  Johannes L. Sch{\"{o}}nberger and
                  Fadime Sener and
                  Bugra Tekin},
  editor       = {Paolo Favaro and
                  Zuzana Kukelova and
                  Atsuto Maki and
                  Anna Rohrbach and
                  Konrad Schindler and
                  Federico Tombari},
  title        = {TrustCLIP: Learning Private Visual Features via Adversarial Reconstruction},
  booktitle    = {Computer Vision - {ECCV} 2026 - 19th European Conference, Malm{\"{o}},
                  Sweden, September 8-12, 2026, Proceedings, Part {XXXIX}},
  series       = {Lecture Notes in Computer Science},
  volume       = {17039},
  pages        = {190--208},
  publisher    = {Springer},
  year         = {2026},
  url          = {https://doi.org/10.1007/978-3-032-37435-6\_11},
  doi          = {10.1007/978-3-032-37435-6\_11},
  bibsource    = {dblp computer science bibliography, https://dblp.org}
}

@inproceedings{DBLP:conf/cvpr/KimMH26,
  author       = {Jeonggon Kim and
                  Heejoon Moon and
                  Je Hyeong Hong},
  title        = {Revisiting Geometric Obfuscation with Dual Convergent Lines for Privacy-Preserving
                  Image Queries in Visual Localization},
  booktitle    = {{IEEE/CVF} Conference on Computer Vision and Pattern Recognition,
                  {CVPR} 2026, Denver, CO, USA, June 3-7, 2026},
  pages        = {113--123},
  publisher    = {Computer Vision Foundation},
  year         = {2026},
  url          = {https://openaccess.thecvf.com/content/CVPR2026/html/Kim\_Revisiting\_Geometric\_Obfuscation\_with\_Dual\_Convergent\_Lines\_for\_Privacy-Preserving\_Image\_CVPR\_2026\_paper.html},
  bibsource    = {dblp computer science bibliography, https://dblp.org}
}

@inproceedings{DBLP:conf/eccv/NasypanyiCOKR26,
  author       = {Oleksii Nasypanyi and
                  Jaemin Cho and
                  Utku Ozbulak and
                  Byungkon Kang and
                  Fran{\c{c}}ois Rameau},
  editor       = {Paolo Favaro and
                  Zuzana Kukelova and
                  Atsuto Maki and
                  Anna Rohrbach and
                  Konrad Schindler and
                  Federico Tombari},
  title        = {Seeing Through the Weights: Privacy Leakage in Scene Coordinate Regression},
  booktitle    = {Computer Vision - {ECCV} 2026 - 19th European Conference, Malm{\"{o}},
                  Sweden, September 8-12, 2026, Proceedings, Part {X}},
  series       = {Lecture Notes in Computer Science},
  volume       = {17010},
  pages        = {118--136},
  publisher    = {Springer},
  year         = {2026},
  url          = {https://doi.org/10.1007/978-3-032-36839-3\_7},
  doi          = {10.1007/978-3-032-36839-3\_7},
  bibsource    = {dblp computer science bibliography, https://dblp.org}
}

@article{DBLP:journals/corr/abs-2605-08371,
  author       = {Haotang Li and
                  Zhenyu Qi and
                  Shaohan Henry Wang and
                  Kebin Peng and
                  Zi Wang and
                  Qing Guo and
                  Sen He and
                  Huanrui Yang},
  title        = {PaceVGGT: Pre-Alternating-Attention Token Pruning for Visual Geometry
                  Transformers},
  journal      = {CoRR},
  volume       = {abs/2605.08371},
  year         = {2026},
  url          = {https://doi.org/10.48550/arXiv.2605.08371},
  doi          = {10.48550/ARXIV.2605.08371},
  eprinttype   = {arXiv},
  eprint       = {2605.08371},
  bibsource    = {dblp computer science bibliography, https://dblp.org}
}

@inproceedings{DBLP:conf/cvpr/PanWW26,
  author       = {Zhizhen Pan and
                  Hesong Wang and
                  Huan Wang},
  title        = {{QVGGT:} Post-Training Quantized Visual Geometry Grounded Transformer},
  booktitle    = {{IEEE/CVF} Conference on Computer Vision and Pattern Recognition,
                  {CVPR} 2026, Denver, CO, USA, June 3-7, 2026},
  pages        = {7536--7545},
  publisher    = {Computer Vision Foundation},
  year         = {2026},
  url          = {https://openaccess.thecvf.com/content/CVPR2026/html/Pan\_QVGGT\_Post-Training\_Quantized\_Visual\_Geometry\_Grounded\_Transformer\_CVPR\_2026\_paper.html},
  bibsource    = {dblp computer science bibliography, https://dblp.org}
}

@inproceedings{DBLP:conf/iclr/ZhengMTX26,
  author       = {Boyang Zheng and
                  Nanye Ma and
                  Shengbang Tong and
                  Saining Xie},
  editor       = {Carl Vondrick and
                  Bharath Hariharan and
                  Colin Raffel and
                  Lerrel Pinto and
                  Diyi Yang and
                  Aleksandra Faust},
  title        = {Diffusion Transformers with Representation Autoencoders},
  booktitle    = {The Fourteenth International Conference on Learning Representations,
                  {ICLR} 2026, Rio de Janeiro, Brazil, April 23-27, 2026},
  publisher    = {proceedings.iclr.cc},
  year         = {2026},
  url          = {https://proceedings.iclr.cc/paper\_files/paper/2026/hash/3c4141c12660ad3625eb4ae845e0a6f9-Abstract-Conference.html},
  bibsource    = {dblp computer science bibliography, https://dblp.org}
}

@inproceedings{DBLP:conf/iccv/XiaLLHTZ25,
  author       = {Zhi{-}Wei Xia and
                  Kun{-}Yu Lin and
                  Yuan{-}Ming Li and
                  Wei{-}Jin Huang and
                  Xian{-}Tuo Tan and
                  Wei{-}Shi Zheng},
  title        = {Less Static, More Private: Towards Transferable Privacy-Preserving
                  Action Recognition by Generative Decoupled Learning},
  booktitle    = {{IEEE/CVF} International Conference on Computer Vision, {ICCV} 2025,
                  Honolulu, HI, USA, October 19-25, 2025},
  pages        = {12894--12903},
  publisher    = {{IEEE}},
  year         = {2025},
  url          = {https://doi.org/10.1109/ICCV51701.2025.01198},
  doi          = {10.1109/ICCV51701.2025.01198},
  bibsource    = {dblp computer science bibliography, https://dblp.org}
}

@article{DBLP:journals/corr/abs-2608-23012,
  author       = {Francesco Vultaggio and
                  Predrag Djindjic and
                  Markus Gerke and
                  Sebastian Tschiatschek and
                  Phillipp Fanta{-}Jende},
  title        = {Misanthrope: {A} Privacy-Preserving Keypoint Detector},
  journal      = {CoRR},
  volume       = {abs/2608.23012},
  year         = {2026},
  url          = {https://doi.org/10.48550/arXiv.2608.23012},
  doi          = {10.48550/ARXIV.2608.23012},
  eprinttype   = {arXiv},
  eprint       = {2608.23012},
  bibsource    = {dblp computer science bibliography, https://dblp.org}
}

@inproceedings{DBLP:conf/cvpr/Wang0CCR24,
  author       = {Shuzhe Wang and
                  Vincent Leroy and
                  Yohann Cabon and
                  Boris Chidlovskii and
                  J{\'{e}}r{\^{o}}me Revaud},
  title        = {DUSt3R: Geometric 3D Vision Made Easy},
  booktitle    = {{IEEE/CVF} Conference on Computer Vision and Pattern Recognition,
                  {CVPR} 2024, Seattle, WA, USA, June 16-22, 2024},
  pages        = {20697--20709},
  publisher    = {{IEEE}},
  year         = {2024},
  url          = {https://doi.org/10.1109/CVPR52733.2024.01956},
  doi          = {10.1109/CVPR52733.2024.01956},
  bibsource    = {dblp computer science bibliography, https://dblp.org}
}

@inproceedings{DBLP:conf/cvpr/DongWLCFK025,
  author       = {Siyan Dong and
                  Shuzhe Wang and
                  Shaohui Liu and
                  Lulu Cai and
                  Qingnan Fan and
                  Juho Kannala and
                  Yanchao Yang},
  title        = {Reloc3r: Large-Scale Training of Relative Camera Pose Regression for
                  Generalizable, Fast, and Accurate Visual Localization},
  booktitle    = {{IEEE/CVF} Conference on Computer Vision and Pattern Recognition,
                  {CVPR} 2025, Nashville, TN, USA, June 11-15, 2025},
  pages        = {16739--16752},
  publisher    = {Computer Vision Foundation / {IEEE}},
  year         = {2025},
  url          = {https://openaccess.thecvf.com/content/CVPR2025/html/Dong\_Reloc3r\_Large-Scale\_Training\_of\_Relative\_Camera\_Pose\_Regression\_for\_Generalizable\_CVPR\_2025\_paper.html},
  doi          = {10.1109/CVPR52734.2025.01560},
  bibsource    = {dblp computer science bibliography, https://dblp.org}
}

@article{DBLP:journals/corr/abs-2604-12068,
  author       = {Vojtech Panek and
                  Patrik Beliansky and
                  Zuzana Kukelova and
                  Torsten Sattler},
  title        = {Privacy-Preserving Structureless Visual Localization via Image Obfuscation},
  journal      = {CoRR},
  volume       = {abs/2604.12068},
  year         = {2026},
  url          = {https://doi.org/10.48550/arXiv.2604.12068},
  doi          = {10.48550/ARXIV.2604.12068},
  eprinttype   = {arXiv},
  eprint       = {2604.12068},
  bibsource    = {dblp computer science bibliography, https://dblp.org}
}

@inproceedings{DBLP:conf/iclr/FioresiDS26,
  author       = {Joseph Fioresi and
                  Ishan Rajendrakumar Dave and
                  Mubarak Shah},
  editor       = {Carl Vondrick and
                  Bharath Hariharan and
                  Colin Raffel and
                  Lerrel Pinto and
                  Diyi Yang and
                  Aleksandra Faust},
  title        = {Privacy Beyond Pixels: Latent Anonymization for Privacy-Preserving
                  Video Understanding},
  booktitle    = {The Fourteenth International Conference on Learning Representations,
                  {ICLR} 2026, Rio de Janeiro, Brazil, April 23-27, 2026},
  publisher    = {proceedings.iclr.cc},
  year         = {2026},
  url          = {https://proceedings.iclr.cc/paper\_files/paper/2026/hash/aad2c35b1ec02d5ff3b2dae10942e20c-Abstract-Conference.html},
  bibsource    = {dblp computer science bibliography, https://dblp.org}
}

@inproceedings{DBLP:conf/cvpr/0005CGZV0R21,
  author       = {Abhishek Singh and
                  Ayush Chopra and
                  Ethan Garza and
                  Emily Zhang and
                  Praneeth Vepakomma and
                  Vivek Sharma and
                  Ramesh Raskar},
  title        = {{DISCO:} Dynamic and Invariant Sensitive Channel Obfuscation for Deep
                  Neural Networks},
  booktitle    = {{IEEE} Conference on Computer Vision and Pattern Recognition, {CVPR}
                  2021, virtual, June 19-25, 2021},
  pages        = {12125--12135},
  publisher    = {Computer Vision Foundation / {IEEE}},
  year         = {2021},
  url          = {https://openaccess.thecvf.com/content/CVPR2021/html/Singh\_DISCO\_Dynamic\_and\_Invariant\_Sensitive\_Channel\_Obfuscation\_for\_Deep\_Neural\_CVPR\_2021\_paper.html},
  doi          = {10.1109/CVPR46437.2021.01195},
  bibsource    = {dblp computer science bibliography, https://dblp.org}
}

@inproceedings{DBLP:conf/icml/0001AMFKAEZD25,
  author       = {Roman Bachmann and
                  Jesse Allardice and
                  David Mizrahi and
                  Enrico Fini and
                  Oguzhan Fatih Kar and
                  Elmira Amirloo and
                  Alaaeldin El{-}Nouby and
                  Amir Zamir and
                  Afshin Dehghan},
  editor       = {Aarti Singh and
                  Maryam Fazel and
                  Daniel Hsu and
                  Simon Lacoste{-}Julien and
                  Felix Berkenkamp and
                  Tegan Maharaj and
                  Kiri Wagstaff and
                  Jerry Zhu},
  title        = {FlexTok: Resampling Images into 1D Token Sequences of Flexible Length},
  booktitle    = {Forty-second International Conference on Machine Learning, {ICML}
                  2025, Vancouver, BC, Canada, July 13-19, 2025},
  series       = {Proceedings of Machine Learning Research},
  volume       = {267},
  publisher    = {{PMLR} / OpenReview.net},
  year         = {2025},
  url          = {https://proceedings.mlr.press/v267/bachmann25a.html},
  bibsource    = {dblp computer science bibliography, https://dblp.org}
}

@inproceedings{DBLP:conf/iclr/ChenCCXYTL025,
  author       = {Junyu Chen and
                  Han Cai and
                  Junsong Chen and
                  Enze Xie and
                  Shang Yang and
                  Haotian Tang and
                  Muyang Li and
                  Song Han},
  title        = {Deep Compression Autoencoder for Efficient High-Resolution Diffusion
                  Models},
  booktitle    = {The Thirteenth International Conference on Learning Representations,
                  {ICLR} 2025, Singapore, April 24-28, 2025},
  publisher    = {OpenReview.net},
  year         = {2025},
  url          = {https://openreview.net/forum?id=wH8XXUOUZU},
  bibsource    = {dblp computer science bibliography, https://dblp.org}
}

@inproceedings{DBLP:conf/eccv/LaskarMBWK24,
  author       = {Zakaria Laskar and
                  Iaroslav Melekhov and
                  Assia Benbihi and
                  Shuzhe Wang and
                  Juho Kannala},
  editor       = {Ales Leonardis and
                  Elisa Ricci and
                  Stefan Roth and
                  Olga Russakovsky and
                  Torsten Sattler and
                  G{\"{u}}l Varol},
  title        = {Differentiable Product Quantization for Memory Efficient Camera Relocalization},
  booktitle    = {Computer Vision - {ECCV} 2024 - 18th European Conference, Milan, Italy,
                  September 29-October 4, 2024, Proceedings, Part {LXXXV}},
  series       = {Lecture Notes in Computer Science},
  volume       = {15143},
  pages        = {470--489},
  publisher    = {Springer},
  year         = {2024},
  url          = {https://doi.org/10.1007/978-3-031-73013-9\_27},
  doi          = {10.1007/978-3-031-73013-9\_27},
  bibsource    = {dblp computer science bibliography, https://dblp.org}
}

@inproceedings{DBLP:conf/cvpr/WangCKV0N25,
  author       = {Jianyuan Wang and
                  Minghao Chen and
                  Nikita Karaev and
                  Andrea Vedaldi and
                  Christian Rupprecht and
                  David Novotn{\'{y}}},
  title        = {{VGGT:} Visual Geometry Grounded Transformer},
  booktitle    = {{IEEE/CVF} Conference on Computer Vision and Pattern Recognition,
                  {CVPR} 2025, Nashville, TN, USA, June 11-15, 2025},
  pages        = {5294--5306},
  publisher    = {Computer Vision Foundation / {IEEE}},
  year         = {2025},
  url          = {https://openaccess.thecvf.com/content/CVPR2025/html/Wang\_VGGT\_Visual\_Geometry\_Grounded\_Transformer\_CVPR\_2025\_paper.html},
  doi          = {10.1109/CVPR52734.2025.00499},
  bibsource    = {dblp computer science bibliography, https://dblp.org}
}

@inproceedings{DBLP:conf/cvpr/LiS18,
  author       = {Zhengqi Li and
                  Noah Snavely},
  title        = {MegaDepth: Learning Single-View Depth Prediction From Internet Photos},
  booktitle    = {2018 {IEEE} Conference on Computer Vision and Pattern Recognition,
                  {CVPR} 2018, Salt Lake City, UT, USA, June 18-22, 2018},
  pages        = {2041--2050},
  publisher    = {Computer Vision Foundation / {IEEE} Computer Society},
  year         = {2018},
  url          = {http://openaccess.thecvf.com/content\_cvpr\_2018/html/Li\_MegaDepth\_Learning\_Single-View\_CVPR\_2018\_paper.html},
  doi          = {10.1109/CVPR.2018.00218},
  bibsource    = {dblp computer science bibliography, https://dblp.org}
}

@inproceedings{DBLP:conf/cvpr/LingSTZXWYGYLLS24,
  author       = {Lu Ling and
                  Yichen Sheng and
                  Zhi Tu and
                  Wentian Zhao and
                  Cheng Xin and
                  Kun Wan and
                  Lantao Yu and
                  Qianyu Guo and
                  Zixun Yu and
                  Yawen Lu and
                  Xuanmao Li and
                  Xingpeng Sun and
                  Rohan Ashok and
                  Aniruddha Mukherjee and
                  Hao Kang and
                  Xiangrui Kong and
                  Gang Hua and
                  Tianyi Zhang and
                  Bedrich Benes and
                  Aniket Bera},
  title        = {{DL3DV-10K:} {A} Large-Scale Scene Dataset for Deep Learning-based
                  3D Vision},
  booktitle    = {{IEEE/CVF} Conference on Computer Vision and Pattern Recognition,
                  {CVPR} 2024, Seattle, WA, USA, June 16-22, 2024},
  pages        = {22160--22169},
  publisher    = {{IEEE}},
  year         = {2024},
  url          = {https://doi.org/10.1109/CVPR52733.2024.02092},
  doi          = {10.1109/CVPR52733.2024.02092},
  bibsource    = {dblp computer science bibliography, https://dblp.org}
}

@inproceedings{DBLP:conf/cvpr/ZhangIESW18,
  author       = {Richard Zhang and
                  Phillip Isola and
                  Alexei A. Efros and
                  Eli Shechtman and
                  Oliver Wang},
  title        = {The Unreasonable Effectiveness of Deep Features as a Perceptual Metric},
  booktitle    = {2018 {IEEE} Conference on Computer Vision and Pattern Recognition,
                  {CVPR} 2018, Salt Lake City, UT, USA, June 18-22, 2018},
  pages        = {586--595},
  publisher    = {Computer Vision Foundation / {IEEE} Computer Society},
  year         = {2018},
  url          = {http://openaccess.thecvf.com/content\_cvpr\_2018/html/Zhang\_The\_Unreasonable\_Effectiveness\_CVPR\_2018\_paper.html},
  doi          = {10.1109/CVPR.2018.00068},
  bibsource    = {dblp computer science bibliography, https://dblp.org}
}

@article{DBLP:journals/tip/WangBSS04,
  author       = {Zhou Wang and
                  Alan C. Bovik and
                  Hamid R. Sheikh and
                  Eero P. Simoncelli},
  title        = {Image quality assessment: from error visibility to structural similarity},
  journal      = {{IEEE} Trans. Image Process.},
  volume       = {13},
  number       = {4},
  pages        = {600--612},
  year         = {2004},
  url          = {https://doi.org/10.1109/TIP.2003.819861},
  doi          = {10.1109/TIP.2003.819861},
  bibsource    = {dblp computer science bibliography, https://dblp.org}
}

@inproceedings{DBLP:conf/nips/SunGSLL023,
  author       = {Xiaoxiao Sun and
                  Nidham Gazagnadou and
                  Vivek Sharma and
                  Lingjuan Lyu and
                  Hongdong Li and
                  Liang Zheng},
  editor       = {Alice Oh and
                  Tristan Naumann and
                  Amir Globerson and
                  Kate Saenko and
                  Moritz Hardt and
                  Sergey Levine},
  title        = {Privacy Assessment on Reconstructed Images: Are Existing Evaluation
                  Metrics Faithful to Human Perception?},
  booktitle    = {Advances in Neural Information Processing Systems 36: Annual Conference
                  on Neural Information Processing Systems 2023, NeurIPS 2023, New Orleans,
                  LA, USA, December 10 - 16, 2023},
  year         = {2023},
  url          = {http://papers.nips.cc/paper\_files/paper/2023/hash/2082273791021571c410f41d565d0b45-Abstract-Conference.html},
  bibsource    = {dblp computer science bibliography, https://dblp.org}
}

@inproceedings{DBLP:conf/iccv/SpecialeSSP19,
  author       = {Pablo Speciale and
                  Johannes L. Sch{\"{o}}nberger and
                  Sudipta N. Sinha and
                  Marc Pollefeys},
  title        = {Privacy Preserving Image Queries for Camera Localization},
  booktitle    = {2019 {IEEE/CVF} International Conference on Computer Vision, {ICCV}
                  2019, Seoul, Korea (South), October 27 - November 2, 2019},
  pages        = {1486--1496},
  publisher    = {{IEEE}},
  year         = {2019},
  url          = {https://doi.org/10.1109/ICCV.2019.00157},
  doi          = {10.1109/ICCV.2019.00157},
  bibsource    = {dblp computer science bibliography, https://dblp.org}
}

@inproceedings{DBLP:conf/cvpr/PittalugaKKS19,
  author       = {Francesco Pittaluga and
                  Sanjeev J. Koppal and
                  Sing Bing Kang and
                  Sudipta N. Sinha},
  title        = {Revealing Scenes by Inverting Structure From Motion Reconstructions},
  booktitle    = {{IEEE} Conference on Computer Vision and Pattern Recognition, {CVPR}
                  2019, Long Beach, CA, USA, June 16-20, 2019},
  pages        = {145--154},
  publisher    = {Computer Vision Foundation / {IEEE}},
  year         = {2019},
  url          = {http://openaccess.thecvf.com/content\_CVPR\_2019/html/Pittaluga\_Revealing\_Scenes\_by\_Inverting\_Structure\_From\_Motion\_Reconstructions\_CVPR\_2019\_paper.html},
  doi          = {10.1109/CVPR.2019.00023},
  bibsource    = {dblp computer science bibliography, https://dblp.org}
}

@inproceedings{DBLP:conf/cvpr/PietrantoniHSC23,
  author       = {Maxime Pietrantoni and
                  Martin Humenberger and
                  Torsten Sattler and
                  Gabriela Csurka},
  title        = {SegLoc: Learning Segmentation-Based Representations for Privacy-Preserving
                  Visual Localization},
  booktitle    = {{IEEE/CVF} Conference on Computer Vision and Pattern Recognition,
                  {CVPR} 2023, Vancouver, BC, Canada, June 17-24, 2023},
  pages        = {15380--15391},
  publisher    = {{IEEE}},
  year         = {2023},
  url          = {https://doi.org/10.1109/CVPR52729.2023.01476},
  doi          = {10.1109/CVPR52729.2023.01476},
  bibsource    = {dblp computer science bibliography, https://dblp.org}
}

@article{DBLP:journals/corr/abs-2511-15316,
  author       = {Zhihan Ren and
                  Lijun He and
                  Jiaxi Liang and
                  Xinzhu Fu and
                  Haixia Bi and
                  Fan Li},
  title        = {What Your Features Reveal: Data-Efficient Black-Box Feature Inversion
                  Attack for Split DNNs},
  journal      = {CoRR},
  volume       = {abs/2511.15316},
  year         = {2025},
  url          = {https://doi.org/10.48550/arXiv.2511.15316},
  doi          = {10.48550/ARXIV.2511.15316},
  eprinttype   = {arXiv},
  eprint       = {2511.15316},
  bibsource    = {dblp computer science bibliography, https://dblp.org}
}

@inproceedings{DBLP:conf/iclr/ShenZQZJZC26,
  author       = {You Shen and
                  Zhipeng Zhang and
                  Yansong Qu and
                  Xiawu Zheng and
                  Jiayi Ji and
                  Shengchuan Zhang and
                  Liujuan Cao},
  editor       = {Carl Vondrick and
                  Bharath Hariharan and
                  Colin Raffel and
                  Lerrel Pinto and
                  Diyi Yang and
                  Aleksandra Faust},
  title        = {FastVGGT: Fast Visual Geometry Transformer},
  booktitle    = {The Fourteenth International Conference on Learning Representations,
                  {ICLR} 2026, Rio de Janeiro, Brazil, April 23-27, 2026},
  publisher    = {proceedings.iclr.cc},
  year         = {2026},
  url          = {https://proceedings.iclr.cc/paper\_files/paper/2026/hash/9f5b159f2c1d216d73bc0c289763dbfc-Abstract-Conference.html},
  bibsource    = {dblp computer science bibliography, https://dblp.org}
}

@article{DBLP:journals/corr/abs-2507-13347,
  author       = {Yifan Wang and
                  Jianjun Zhou and
                  Haoyi Zhu and
                  Wenzheng Chang and
                  Yang Zhou and
                  Zizun Li and
                  Junyi Chen and
                  Jiangmiao Pang and
                  Chunhua Shen and
                  Tong He},
  title        = {{\(\pi\)}\({}^{\mbox{3}}\): Scalable Permutation-Equivariant Visual
                  Geometry Learning},
  journal      = {CoRR},
  volume       = {abs/2507.13347},
  year         = {2025},
  url          = {https://doi.org/10.48550/arXiv.2507.13347},
  doi          = {10.48550/ARXIV.2507.13347},
  eprinttype   = {arXiv},
  eprint       = {2507.13347},
  bibsource    = {dblp computer science bibliography, https://dblp.org}
}

@inproceedings{DBLP:conf/iccv/ZhangRA23,
  author       = {Lvmin Zhang and
                  Anyi Rao and
                  Maneesh Agrawala},
  title        = {Adding Conditional Control to Text-to-Image Diffusion Models},
  booktitle    = {{IEEE/CVF} International Conference on Computer Vision, {ICCV} 2023,
                  Paris, France, October 1-6, 2023},
  pages        = {3813--3824},
  publisher    = {{IEEE}},
  year         = {2023},
  url          = {https://doi.org/10.1109/ICCV51070.2023.00355},
  doi          = {10.1109/ICCV51070.2023.00355},
  bibsource    = {dblp computer science bibliography, https://dblp.org}
}

@inproceedings{DBLP:conf/iccv/ZhuLXXX25,
  author    = {Yongxin Zhu and
               Bocheng Li and
               Yifei Xin and
               Zhihua Xia and
               Linli Xu},
  title     = {Addressing Representation Collapse in Vector Quantized Models
               with One Linear Layer},
  booktitle = {{IEEE/CVF} International Conference on Computer Vision,
               {ICCV} 2025, Honolulu, HI, USA, October 19-25, 2025},
  pages     = {22968--22977},
  publisher = {{IEEE}},
  year      = {2025},
  url       = {https://doi.org/10.1109/ICCV51701.2025.02132},
  doi       = {10.1109/ICCV51701.2025.02132},
  bibsource = {dblp computer science bibliography, https://dblp.org}
}

@inproceedings{DBLP:conf/iclr/ValiBS26,
  author    = {Mohammad Hassan Vali and
               Tom B{\"{a}}ckstr{\"{o}}m and
               Arno Solin},
  editor    = {Carl Vondrick and
               Bharath Hariharan and
               Colin Raffel and
               Lerrel Pinto and
               Diyi Yang and
               Aleksandra Faust},
  title     = {DiVeQ: Differentiable Vector Quantization Using
               the Reparameterization Trick},
  booktitle = {The Fourteenth International Conference on Learning
               Representations, {ICLR} 2026, Rio de Janeiro, Brazil,
               April 23-27, 2026},
  publisher = {proceedings.iclr.cc},
  year      = {2026},
  url       = {https://proceedings.iclr.cc/paper\_files/paper/2026/hash/1e6dcc16ffa7ced2228d1f2fdc8b5adf-Abstract-Conference.html},
  bibsource = {dblp computer science bibliography, https://dblp.org}
}

@article{DBLP:journals/corr/abs-2605-26230,
  author    = {Jin Hyeon Kim and
               Jaeeun Lee and
               Claire Kim and
               Kyoungjin Oh and
               Paul Hyunbin Cho and
               Jaewon Min and
               Yeji Choi and
               Jihye Park and
               Hyunhee Park and
               Minkyu Park and
               Seungryong Kim},
  title     = {Geometry-Aware Representation Denoising for Robust
               Multi-view 3D Reconstruction},
  journal   = {CoRR},
  volume    = {abs/2605.26230},
  year      = {2026},
  doi       = {10.48550/arXiv.2605.26230},
  url       = {https://doi.org/10.48550/arXiv.2605.26230},
  eprinttype = {arXiv},
  eprint    = {2605.26230}
}

@inproceedings{DBLP:conf/cvpr/DosovitskiyB16,
  author = {Alexey Dosovitskiy and Thomas Brox},
  title = {Inverting Visual Representations with Convolutional Networks},
  booktitle = {IEEE Conference on Computer Vision and Pattern Recognition},
  pages = {4829--4837},
  year = {2016},
  doi = {10.1109/CVPR.2016.522}
}

@inproceedings{DBLP:conf/wacv/AllakhverdovTGK26,
  author = {Eduard Allakhverdov and Dmitrii Tarasov and Elizaveta Goncharova and Andrey Kuznetsov},
  title = {Feature Inversion as a Lens on Vision Encoders},
  booktitle = {IEEE/CVF Winter Conference on Applications of Computer Vision},
  pages = {3598--3605},
  year = {2026},
  doi = {10.1109/WACV61042.2026.00351}
}

@article{DBLP:journals/corr/abs-2204-06125,
  author = {Aditya Ramesh and Prafulla Dhariwal and Alex Nichol and Casey Chu and Mark Chen},
  title = {Hierarchical Text-Conditional Image Generation with {CLIP} Latents},
  journal = {CoRR},
  volume = {abs/2204.06125},
  year = {2022},
  doi = {10.48550/arXiv.2204.06125}
}

@inproceedings{DBLP:conf/nips/YangLWHRXY22,
  author = {Mengda Yang and Ziang Li and Juan Wang and Hongxin Hu and Ao Ren and Xiaoyang Xu and Wenzhe Yi},
  title = {Measuring Data Reconstruction Defenses in Collaborative Inference Systems},
  booktitle = {Advances in Neural Information Processing Systems},
  volume = {35},
  year = {2022},
  doi = {10.52202/068431-0934}
}

@inproceedings{DBLP:conf/eccv/LeroyCR24,
  author = {Vincent Leroy and Yohann Cabon and J{\'{e}}r{\^{o}}me Revaud},
  title = {Grounding Image Matching in {3D} with {MASt3R}},
  booktitle = {Computer Vision -- ECCV 2024},
  pages = {71--91},
  year = {2024},
  doi = {10.1007/978-3-031-73220-1_5}
}

@inproceedings{DBLP:conf/iclr/MentzerMAT24,
  author = {Fabian Mentzer and David Minnen and Eirikur Agustsson and Michael Tschannen},
  title = {Finite Scalar Quantization: {VQ-VAE} Made Simple},
  booktitle = {International Conference on Learning Representations},
  year = {2024},
  url = {https://openreview.net/forum?id=8ishA3LxN8}
}

@inproceedings{DBLP:conf/iccv/XiaoOT13,
  author = {Jianxiong Xiao and Andrew Owens and Antonio Torralba},
  title = {{SUN3D}: A Database of Big Spaces Reconstructed Using {SfM} and Object Labels},
  booktitle = {IEEE International Conference on Computer Vision},
  pages = {1625--1632},
  year = {2013},
  doi = {10.1109/ICCV.2013.458}
}

@inproceedings{DBLP:conf/cvpr/DaiCSHFN17,
  author = {Angela Dai and Angel X. Chang and Manolis Savva and Maciej Halber and Thomas Funkhouser and Matthias Nie{\ss}ner},
  title = {{ScanNet}: Richly-Annotated {3D} Reconstructions of Indoor Scenes},
  booktitle = {IEEE Conference on Computer Vision and Pattern Recognition},
  pages = {2432--2443},
  year = {2017},
  doi = {10.1109/CVPR.2017.261}
}

@inproceedings{DBLP:conf/nips/EigenPF14,
  author = {David Eigen and Christian Puhrsch and Rob Fergus},
  title = {Depth Map Prediction from a Single Image using a Multi-Scale Deep Network},
  booktitle = {Advances in Neural Information Processing Systems},
  pages = {2366--2374},
  year = {2014},
  url = {https://papers.nips.cc/paper_files/paper/2014/hash/91c56ce4a249fae5419b90cba831e303-Abstract.html}
}

@inproceedings{DBLP:conf/iccv/GodardAFB19,
  author = {Cl{\'{e}}ment Godard and Oisin Mac Aodha and Michael Firman and Gabriel J. Brostow},
  title = {Digging Into Self-Supervised Monocular Depth Estimation},
  booktitle = {IEEE/CVF International Conference on Computer Vision},
  pages = {3827--3837},
  year = {2019},
  doi = {10.1109/ICCV.2019.00393}
}

@article{DBLP:journals/corr/BengioLC13,
  author = {Yoshua Bengio and Nicholas L{\'{e}}onard and Aaron C. Courville},
  title = {Estimating or Propagating Gradients Through Stochastic Neurons for Conditional Computation},
  journal = {CoRR},
  volume = {abs/1308.3432},
  year = {2013},
  doi = {10.48550/arXiv.1308.3432}
}

@book{DBLP:books/sp/Jolliffe86,
  author = {Ian T. Jolliffe},
  title = {Principal Component Analysis},
  series = {Springer Series in Statistics},
  publisher = {Springer},
  year = {1986},
  doi = {10.1007/978-1-4757-1904-8},
  isbn = {978-1-4757-1906-2}
}
